# Cross-Scene Vector Radiomap Prediction via Flow Matching over Scatterer Parameters

Yi Zhang, *Member, IEEE,* Wenli Li, Haiyan Fan,
Bin Wang, *Member, IEEE,* and Guangxu Zhu, *Member, IEEE*

***Abstract*—A transmitter at a new site can excite scattering modes that were barely observable during measurement. We study when measurements at existing sites suffice to predict the complex vector scattered field under new illuminations. Using a coupled vector spherical wave model, we show that the target field is predictable to first order precisely when scene perturbations invisible on the measured links also leave the target links unchanged. Even under multiple scattering, the field perturbation induced by a change in one modal response separates into excitation and reception patterns. We exploit this structure to learn a calibration rule across scenes via conditional flow matching. Starting from coarse geometry, a scatterer-centric Transformer jointly updates scatterer positions and responses using measured field residuals. A propagation-centric graph neural network further learns excitation and reception weights shared by coherent backprojection and link attention. Simulations show that diversifying illumination across sites can improve prediction at a fixed measurement budget even when fitting error increases. In unseen scenes, both networks use a single calibrated scene model to predict radiomaps for new transmitter locations, beams, and receivers.**

## I. INTRODUCTION

BASE station planning requires predictions for candidate transmitter (TX) sites and beams before deployment. Channel knowledge maps (CKMs) support this task by associating propagation information with the endpoints of a link [1], [2]. Available measurements, however, often cover only existing TXs. A candidate site may excite scattering modes that contribute little to those measurements. Accurate prediction then depends on which properties of the environment the measurements constrain.

Moving a receiver (RX) samples the field under a given illumination. Moving the TX or steering its beam changes the illumination itself. We address both changes at two levels. *Within a scene*, one calibrated set of scatterer positions and responses serves multiple link configurations. *Across scenes*, the same propagation laws relate field errors to errors in those parameters. We exploit this common structure to learn a calibration rule for new environments.

For coverage prediction, statistical models of sparse gains [3], adversarial learning of attenuation and shadowing [4], and diffusion models conditioned on layouts [5] estimate spatial variations in power. Coherent transmission additionally requires the relative phases of the beam responses. Predicting the three complex components of the electric field preserves this information and allows the receive polarization to be specified after calibration.

Several methods predict unmeasured links by estimating the responses of scatterers shared with the measured links. Sun *et al.* [6], [7] estimate scatterer responses from spatially averaged gains and exploit angular correlation to estimate the power redirected by virtual scatterers into unmeasured directions. Ma *et al.* [8] use coarse geometry and sparse measurements to estimate bidirectional power transfer between arbitrary TX and RX locations. Learned spatial representations provide a complementary approach. $\text{NeRF}^2$ [9] represents propagation by a continuous radio field, while RF-3DGS [10] renders spatial spectra and path attributes at new RX locations. BiWGS [11] learns bidirectional scattering patterns and complex attenuation to accommodate changes at both ends of a link.

Propagation graphs provide a natural description of the paths between transmitters and receivers. Wang *et al.* [12] use a graph convolutional network to estimate scattering coefficients from ray-tracing data. A directed propagation graph then sums contributions of successive scattering events to predict channels at new RXs within each environment. Other graph models encode spatial and spectral correlations [13] or relations among TXs, RXs, and obstacles [14]. Liu *et al.* [15] connect ray-traced paths to TXs, reflectors, and RXs for path-loss prediction across layouts. The propagation graph in [12] carries field contributions toward the RXs. Our calibration problem uses the paths in reverse. The difference between predicted and measured complex fields must be assigned to the scatterers whose positions and responses could explain it. A single observation can support changes at several centers, and the relevance of that observation to each center depends on both propagation legs.

Two effects govern prediction under a change of illumination. At a fixed TX, linearity recovers the response to any beam synthesized from the measured beams. Other beams can produce fields outside the span of the measured responses. Moving the TX changes the excitation itself. To determine which ambiguities affect prediction, we compare the field changes induced by the same scene perturbation on measured and target links.

Differentiable ray tracing offers one route to calibrating material properties and scattering patterns along modeled paths [16]. We adopt a coupled vector spherical wave (VSW)

Yi Zhang, Wenli Li, Bin Wang, and Guangxu Zhu are with Shenzhen Research Institute of Big Data and The Chinese University of Hong Kong (Shenzhen), Shenzhen 518172, China (e-mail: zhangyi@sribd.cn, liiwenlii@163.com, wangbin@sribd.cn, gxzhu@sribd.cn). (Corresponding author: Guangxu Zhu.)

Haiyan Fan is with the School of Mechanical Engineering, Southeast University, Nanjing 211189, China (e-mail: haiyan.fan@seu.edu.cn).

representation [17], [18]. Each scatterer converts incident modes into outgoing modes that can illuminate the other scatterers. An initial point cloud associates each scatterer with an approximate location. We estimate corrections to these locations and the complex modal responses from coherent measurements of the scattered field.

The effect of a change in one modal response factors into the excitation of that mode and its radiation to the RXs, including multiple scattering. This factorization identifies weakly observed modes and supplies a field pattern for assigning a measured residual to each mode. Related approaches to full-wave inversion use backpropagated observations [19] or learned iterations of subspace optimization [20], [21]. Here a coherent projection onto modal field patterns and its spatial derivatives guide joint updates of positions and responses.

Several positions and responses can fit the same measurements. Averaging the positions of these fits can disrupt the phases responsible for their agreement. We retain individual fits as training endpoints and use conditional flow matching (FM) [22] to learn a velocity field over scene parameters. Previous wireless applications of FM include channel estimation [23] and map construction [24]. In our formulation, a trajectory yields a calibrated environment from which the VSW model can predict many links. The current scene estimate determines the physical feedback at every step.

A scatterer-centric Transformer [25], [26] coordinates these corrections. A propagation-centric heterogeneous graph neural network (GNN) further relates observations that share an excitation or reception path. The Transformer compares corrections across centers after coherent summation. The GNN can also adjust the influence of individual paths before their contributions combine.

Our contributions are as follows.

- *Predictability under a change of illumination.* We show how the excitation and reception of a single mode determine the field change induced by a finite change in its response, including multiple scattering. For joint position and response errors, we characterize when the measured links determine the target field to first order. At a measured TX, we bound the prediction error on the component outside the span of the measured beam responses.
- *Cross-scene calibration with physical feedback.* We learn a common calibration rule from multiple fits per training configuration. The Transformer coordinates scatterer updates using the coupled residual. The heterogeneous GNN shares excitation and reception weights between coherent backprojection and link attention. We derive how these weights change the overlap between modal patterns while preserving the phases of their individual contributions.
- *Prediction on unseen configurations.* We show that distributing a fixed number of illuminations across more sites can improve prediction even when fitting error increases. With the measurements fixed, both networks predict responses beyond the span of the measured beams. The GNN lowers the median normalized mean-square error (NMSE) relative to the Transformer across all five unmeasured link configurations.

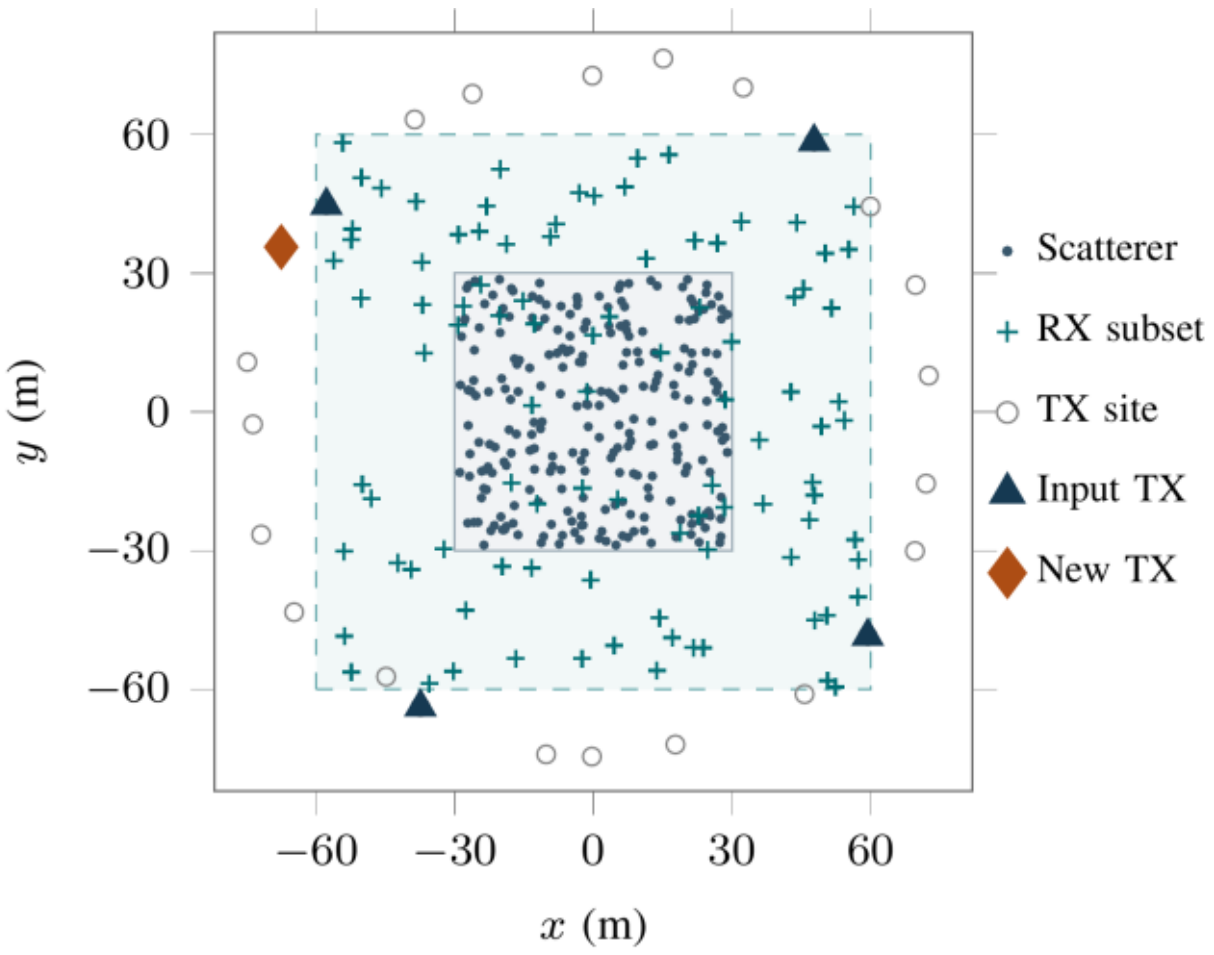

Fig. 1. Plan view of development scene 57225. The inner square contains 256 scatterers. The dashed square is the RX footprint. Only the common subset of 96 observed RXs is shown. The new TX is separated in azimuth by $9.9^\circ$ from the closest input TX.

Section II develops the propagation model and predictability analysis. Section III derives the calibration rule and the two velocity networks. Section IV presents the experiments. Section V discusses measurement design and model sensitivity, and Section VI concludes the paper.

## II. System Model and Radiomap Predictability

The measured and planned TX sites in Fig. 1 share one scattering environment. We separate the response of this environment from the excitation and reception operators to analyze prediction under a change of link configuration.

### *A. Problem Formulation*

We consider a static scene at wavelength $\lambda$ above a perfectly electrically conducting (PEC) plane at $z = 0$. Let $\boldsymbol{r}_s, \boldsymbol{r}_r \in \mathbb{R}^3$ denote the TX and RX positions. For beam $i$, we expand the field radiated by the TX in $M$ outgoing vector spherical waves (VSWs) centered at $\boldsymbol{r}_s$. The TX modal coefficient vector $\boldsymbol{s}[i] \in \mathbb{C}^M$ contains one complex coefficient per mode. With multiple TXs, illumination $\nu = (a, i)$ specifies site $a$ at $\boldsymbol{r}_s[a]$ and beam $i$ with TX modal coefficients $\boldsymbol{s}_a[i]$.

At RX $r$, the total field $\boldsymbol{E}_{\text{total},r}[\nu]$ includes a known background $\boldsymbol{E}_{\text{bg},r}[\nu]$ comprising the direct field and its ground reflection. The vector radiomap gives the scattered field

$$\boldsymbol{E}_{\text{scatter},r}[\nu] = \boldsymbol{E}_{\text{total},r}[\nu] - \boldsymbol{E}_{\text{bg},r}[\nu] \in \mathbb{C}^3. \tag{1}$$

This field includes all paths through a scatterer, even if they also reflect off the ground. Superscripts $\mathsf{T}$ and $\mathsf{H}$ denote transpose and Hermitian transpose. Given the predicted field, we can choose a receive polarization with calibrated response $\boldsymbol{h}_r \in \mathbb{C}^3$ and obtain the scalar channel $\boldsymbol{h}_r^{\mathsf{H}} \boldsymbol{E}_{\text{total},r}[\nu]$.

A configuration $\mathcal{S}$ specifies $Q$ RX locations and $P$ illuminations. Each column of $\boldsymbol{Y}_{\mathcal{S}} \in \mathbb{C}^{3Q \times P}$ stacks the three scattered-field components at all RXs for one illumination.

The measurement configuration $\mathcal{O}$ comprises the links whose measured fields $\boldsymbol{Y}_{\text{meas}}$ we use to calibrate the scene. The target configuration $\mathcal{Q}$ comprises the links whose fields $\boldsymbol{Y}_{\text{tar}}$ we predict from that scene. The TX and RX positions and the TX modal coefficients are known for both configurations. The numbers of RXs and illuminations may differ.

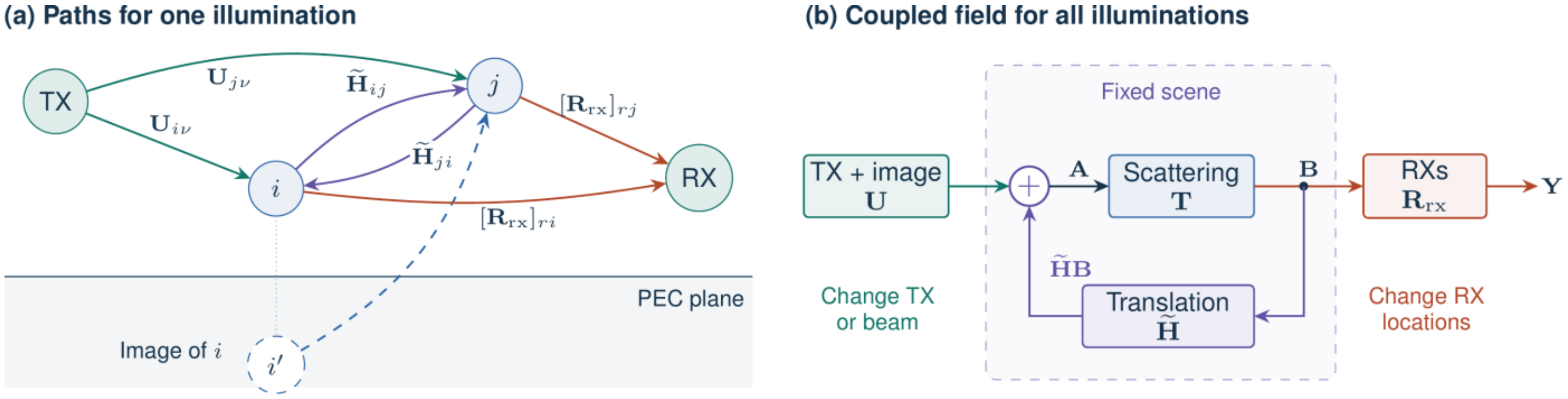

Fig. 2. From propagation paths to the coupled field. (a) For illumination $\nu$, $\boldsymbol{U}_{j\nu}$ is the TX contribution at scatterer $j$. The block $\widetilde{\boldsymbol{H}}_{ij}$ combines the direct and reflected paths from $i$ to $j$. The dashed path starts at the image $i'$ of $i$. The receive block $[\boldsymbol{R}_{\mathrm{rx}}]_{rj}$ maps the outgoing coefficients at $j$ to the field at RX $r$. (b) The incident coefficients $\boldsymbol{A}$ combine the TX contribution $\boldsymbol{U}$ and the returned field $\widetilde{\boldsymbol{H}}\boldsymbol{B}$. The scattering matrix $\boldsymbol{T}$ maps $\boldsymbol{A}$ to the outgoing coefficients $\boldsymbol{B}$, and $\boldsymbol{R}_{\mathrm{rx}}$ maps $\boldsymbol{B}$ to the scattered field matrix $\boldsymbol{Y}$.

For a scene with $J$ equivalent scatterers, we assume an integrated sensing and communication (ISAC) system provides an initial point $\bar{\boldsymbol{r}}_j \in \mathbb{R}^3$ for each scatterer $j = 1, \ldots, J$. The corresponding scattering center satisfies

$$\boldsymbol{r}_j = \bar{\boldsymbol{r}}_j + \Delta\boldsymbol{r}_j, \qquad \| \Delta\boldsymbol{r}_j \|_2 \leq 1.5\lambda,$$

where $\Delta\boldsymbol{r}_j$ is the unknown offset and $\|\cdot\|_2$ denotes the Euclidean norm. We collect the initial points, offsets, and centers in $\bar{\boldsymbol{R}}$, $\Delta\boldsymbol{R}$, and $\boldsymbol{R}$, respectively.

The forward operator $\mathcal{F}_{\mathcal{S}}$ maps the common scene parameters $\eta$ (positions and scattering responses) to a field matrix in $\mathbb{C}^{3Q \times P}$. For $\boldsymbol{Y}_{\mathcal{S}} \neq \boldsymbol{0}$, the linear normalized mean-square error (NMSE) is

$$\mathcal{E}_{\mathcal{S}}(\eta) = \frac{\|\mathcal{F}_{\mathcal{S}}(\eta) - \boldsymbol{Y}_{\mathcal{S}}\|_{\mathrm{F}}^2}{\|\boldsymbol{Y}_{\mathcal{S}}\|_{\mathrm{F}}^2}. \tag{2}$$

Here $\|\cdot\|_{\mathrm{F}}$ denotes the Frobenius norm. The calibration rule $\mathcal{A}_\theta$ uses only the initial points, the measured fields, and the measurement configuration. For fixed network parameters $\theta$, the prediction takes the form

$$\hat{\eta} = \mathcal{A}_\theta(\bar{\boldsymbol{R}}, \boldsymbol{Y}_{\mathrm{meas}}, \mathcal{O}), \qquad \widehat{\boldsymbol{Y}}_{\mathrm{tar}} = \mathcal{F}_{\mathcal{Q}}(\hat{\eta}).$$

The first operation is performed once per scene. Only the second depends on the target TX, beam, and RX locations. We evaluate $\mathcal{E}_{\mathcal{Q}}(\hat{\eta})$ on unmeasured links and use $\mathcal{E}_{\mathcal{O}}(\hat{\eta})$ to assess the fit to the available observations.

### *B. Vector Spherical Waves and Ground Reflection*

For a single illumination, we omit $\nu$ and denote the TX modal coefficient vector by $\boldsymbol{s}$. At center $\boldsymbol{r}_j$, we expand the incident field in regular VSWs with coefficients $\boldsymbol{a}_j$ and the scattered field in outgoing VSWs with coefficients $\boldsymbol{b}_j$. The transition matrix $\boldsymbol{T}_j \in \mathbb{C}^{M \times M}$ of scatterer $j$ relates the two expansions [27], [28] through

$$\boldsymbol{b}_j = \boldsymbol{T}_j \boldsymbol{a}_j, \qquad \boldsymbol{a}_j, \boldsymbol{b}_j \in \mathbb{C}^M. \tag{3}$$

Each column of $\boldsymbol{T}_j$ gives the outgoing coefficients for unit excitation of one incident mode. The same $\boldsymbol{T}_j$ applies to every illumination.

At a local displacement $\boldsymbol{r} \in \mathbb{R}^3$, each column of the VSW basis matrix $\boldsymbol{V}^{(s)}(\boldsymbol{r}) \in \mathbb{C}^{3 \times M}$ gives the field of one unit-amplitude mode. Regular waves ($s = \mathrm{reg}$) remain finite at the center. Outgoing waves ($s = \mathrm{out}$) radiate away from it. At $\boldsymbol{r}_j + \boldsymbol{r}$, the incident and scattered fields are

$$\begin{aligned} \boldsymbol{E}_{\mathrm{inc},j}(\boldsymbol{r}) &= \boldsymbol{V}^{(\mathrm{reg})}(\boldsymbol{r})\boldsymbol{a}_j, \\ \boldsymbol{E}_{\mathrm{scatter},j}(\boldsymbol{r}) &= \boldsymbol{V}^{(\mathrm{out})}(\boldsymbol{r})\boldsymbol{b}_j. \end{aligned} \tag{4}$$

Similarly, the field radiated by the TX at $\boldsymbol{r}_s + \boldsymbol{r}$ is $\boldsymbol{V}^{(\mathrm{out})}(\boldsymbol{r})\boldsymbol{s}$. We assume time dependence $\exp(-\mathrm{j}\omega t)$ with angular frequency $\omega$, time $t$, and imaginary unit $\mathrm{j}$. Let $k = 2\pi/\lambda$ be the wavenumber, $r = \| \boldsymbol{r} \|_2$, and $\hat{\boldsymbol{r}} = \boldsymbol{r}/r$ for $r > 0$. The scalar outgoing and regular waves are

$$\begin{aligned} u_n^m(\boldsymbol{r}) &= h_n^{(1)}(kr) Y_n^m(\hat{\boldsymbol{r}}), \\ v_\ell^p(\boldsymbol{r}) &= j_\ell(kr) Y_\ell^p(\hat{\boldsymbol{r}}). \end{aligned} \tag{5}$$

Here $h_n^{(1)}$ and $j_\ell$ are the spherical Hankel function of the first kind and the spherical Bessel function, respectively. The unit-norm spherical harmonic $Y_\ell^p$ has degree $\ell$, order $p$, and the Condon–Shortley phase. The TX and scatterer truncation degrees satisfy $N = L$. For $\ell = 1, \ldots, L$ and $q = -\ell, \ldots, \ell$, let $\psi_{\ell q}^{(\mathrm{out})} = u_\ell^q$ and $\psi_{\ell q}^{(\mathrm{reg})} = v_\ell^q$. With $\nabla$ acting on $\boldsymbol{r}$, the two VSW families are

$$\begin{aligned} \boldsymbol{M}_{\ell q}^{(s)}(\boldsymbol{r}) &= \nabla \psi_{\ell q}^{(s)}(\boldsymbol{r}) \times \boldsymbol{r}, \\ \boldsymbol{N}_{\ell q}^{(s)}(\boldsymbol{r}) &= k^{-1} \nabla \times \boldsymbol{M}_{\ell q}^{(s)}(\boldsymbol{r}). \end{aligned} \tag{6}$$

Omitting $\boldsymbol{r}$, the basis matrix in (4) is

$$\boldsymbol{V}^{(s)} = \left[ \underbrace{\boldsymbol{M}_{1,-1}^{(s)} \;\cdots\; \boldsymbol{M}_{L,L}^{(s)}}_{L(L+2)\text{ columns}} \;\middle|\; \underbrace{\boldsymbol{N}_{1,-1}^{(s)} \;\cdots\; \boldsymbol{N}_{L,L}^{(s)}}_{L(L+2)\text{ columns}} \right].$$

Both blocks use increasing degree $\ell$ and, within each degree, increasing order $q$. The basis has $M = 2L(L + 2)$ modes, with 15 in each family for $L = 3$.

In the synthetic scenes, $\boldsymbol{t}_j \in \mathbb{C}^M$ collects the diagonal entries of $\boldsymbol{T}_j$. The $J$ local responses form the block-diagonal scattering matrix $\boldsymbol{T} \in \mathbb{C}^{JM \times JM}$,

$$\boldsymbol{T}_j = \mathrm{diag}(\boldsymbol{t}_j), \qquad \boldsymbol{T} = \mathrm{blkdiag}(\boldsymbol{T}_1, \ldots, \boldsymbol{T}_J). \tag{7}$$

Each entry of $\boldsymbol{t}_j$ scales one incident mode at scatterer $j$.

The VSW addition theorem [29], [30] lets us change the expansion center. Near scatterer $j$ in Fig. 2(a), the field radiated by $i$ admits two descriptions. We can use outgoing waves centered at $\boldsymbol{r}_i$ or regular waves centered at $\boldsymbol{r}_j$.

Let $\boldsymbol{d}_{ij} = \boldsymbol{r}_j - \boldsymbol{r}_i$ point from $i$ to $j$. The same point has local coordinates $\boldsymbol{r}$ at $i$ and $\boldsymbol{r}' = \boldsymbol{r} - \boldsymbol{d}_{ij}$ at $j$. The translation matrix $\boldsymbol{C}(\boldsymbol{d}_{ij}) \in \mathbb{C}^{M \times M}$ converts outgoing coefficients at $i$ to regular coefficients at $j$. For $\| \boldsymbol{r}' \|_2 < \| \boldsymbol{d}_{ij} \|_2$, the truncated expansions satisfy

$$\boldsymbol{V}^{(\mathrm{out})}(\boldsymbol{r})\boldsymbol{b}_i \simeq \boldsymbol{V}^{(\mathrm{reg})}(\boldsymbol{r}')\boldsymbol{C}(\boldsymbol{d}_{ij})\boldsymbol{b}_i. \tag{8}$$

With $\boldsymbol{H}_{ij} = \boldsymbol{C}(\boldsymbol{d}_{ij})$, the direct contribution from $i$ to $\boldsymbol{a}_j$ is $\boldsymbol{H}_{ij}\boldsymbol{b}_i$. For a general displacement $\boldsymbol{d}$, the two VSW families give the block structure

$$\boldsymbol{C}(\boldsymbol{d}) = \begin{bmatrix} \boldsymbol{C}_A(\boldsymbol{d}) & \boldsymbol{C}_B(\boldsymbol{d}) \\ \boldsymbol{C}_B(\boldsymbol{d}) & \boldsymbol{C}_A(\boldsymbol{d}) \end{bmatrix}. \tag{9}$$

The blocks $\boldsymbol{C}_A$ and $\boldsymbol{C}_B$ couple modes within and across families, respectively. Each has size $M/2 \times M/2$. Thus, a change of center can mix modes even for diagonal $\boldsymbol{T}_j$. The Appendix gives the block entries.

Let $\boldsymbol{S}_z = \mathrm{diag}(1,1,-1)$ denote the coordinate reflection operator across the PEC ground plane $z = 0$, so that the mirror image of $\boldsymbol{x}$ is $\boldsymbol{x}^{\mathrm{im}} = \boldsymbol{S}_z\boldsymbol{x}$. With $\pi_{\ell q} = (-1)^{\ell+q}$, the two VSW families satisfy

$$\begin{aligned} \boldsymbol{M}_{\ell q}^{(s)}(\boldsymbol{S}_z\boldsymbol{r}) &= -\pi_{\ell q}\boldsymbol{S}_z\boldsymbol{M}_{\ell q}^{(s)}(\boldsymbol{r}), \\ \boldsymbol{N}_{\ell q}^{(s)}(\boldsymbol{S}_z\boldsymbol{r}) &= \ \pi_{\ell q}\boldsymbol{S}_z\boldsymbol{N}_{\ell q}^{(s)}(\boldsymbol{r}). \end{aligned} \tag{10}$$

On the PEC plane, the local displacements from a source and its image are $\boldsymbol{r}$ and $\boldsymbol{S}_z\boldsymbol{r}$. Since $\boldsymbol{S}_z$ preserves tangential components and $\pi_{\ell q}^2 = 1$, the tangential fields cancel when the source coefficients $b_{\mathrm{M},\ell q}$ and $b_{\mathrm{N},\ell q}$ and their image counterparts (superscript im) satisfy

$$\begin{aligned} b_{\mathrm{M},\ell q}^{\mathrm{im}} &= \ \pi_{\ell q}b_{\mathrm{M},\ell q}, \\ b_{\mathrm{N},\ell q}^{\mathrm{im}} &= -\pi_{\ell q}b_{\mathrm{N},\ell q}. \end{aligned}$$

Let $\boldsymbol{\Pi}$ collect $\pi_{\ell q}$ on its diagonal in modal order. Stacking $\boldsymbol{M}$ above $\boldsymbol{N}$ coefficients yields the image operator $\boldsymbol{\Gamma}$ relating the source vector $\boldsymbol{b}$ to its image $\boldsymbol{b}^{\mathrm{im}}$,

$$\boldsymbol{b}^{\mathrm{im}} = \boldsymbol{\Gamma}\boldsymbol{b}, \qquad \boldsymbol{\Gamma} = \begin{bmatrix} \boldsymbol{\Pi} & \mathbf{0} \\ \mathbf{0} & -\boldsymbol{\Pi} \end{bmatrix}. \tag{11}$$

The TX and scatterer images therefore have coefficients $\boldsymbol{\Gamma}\boldsymbol{s}$ and $\boldsymbol{\Gamma}\boldsymbol{b}_j$, respectively.

### *C. Coupled Scattering and Link Responses*

For a fixed TX and beam, let $\boldsymbol{H}_{sj} = \boldsymbol{C}(\boldsymbol{r}_j - \boldsymbol{r}_s)$ denote the direct translation from the TX to scatterer $j$. Let $\boldsymbol{H}_{sj}^{\mathrm{im}} = \boldsymbol{C}(\boldsymbol{r}_j - \boldsymbol{r}_s^{\mathrm{im}})$ and $\boldsymbol{H}_{ij}^{\mathrm{im}} = \boldsymbol{C}(\boldsymbol{r}_j - \boldsymbol{r}_i^{\mathrm{im}})$ denote translations from the corresponding images. The four contributions to the incident coefficients at $j$ are

$$\boldsymbol{a}_j = \underbrace{\boldsymbol{H}_{sj}\boldsymbol{s}}_{\text{TX}} + \underbrace{\sum_{i \neq j} \boldsymbol{H}_{ij}\,\boldsymbol{b}_i}_{\text{other scatterers}} + \underbrace{\boldsymbol{H}_{sj}^{\mathrm{im}}\boldsymbol{\Gamma}\boldsymbol{s}}_{\text{TX image}} + \underbrace{\sum_{i=1}^{J} \boldsymbol{H}_{ij}^{\mathrm{im}}\,\boldsymbol{\Gamma}\boldsymbol{b}_i}_{\text{all scatterer images}}. \tag{12}$$

The reflected sum includes $i = j$ because radiation can return to its source via the ground. Combining the TX and its image gives

$$\widetilde{\boldsymbol{H}}_{sj} = \boldsymbol{H}_{sj} + \boldsymbol{H}_{sj}^{\mathrm{im}}\boldsymbol{\Gamma} \tag{13}$$

and the effective coupling block from $i$ to $j$,

$$\widetilde{\boldsymbol{H}}_{ij} = \begin{cases} \boldsymbol{H}_{ij} + \boldsymbol{H}_{ij}^{\mathrm{im}}\boldsymbol{\Gamma}, & i \neq j, \\ \boldsymbol{H}_{jj}^{\mathrm{im}}\boldsymbol{\Gamma}, & i = j. \end{cases} \tag{14}$$

For a fixed illumination, the incident coefficients at center $j$ are $\boldsymbol{a}_j = \widetilde{\boldsymbol{H}}_{sj}\boldsymbol{s} + \sum_{i=1}^{J} \widetilde{\boldsymbol{H}}_{ij}\,\boldsymbol{b}_i$. Applying (3) and collecting all unknown outgoing coefficients gives the $j$th block row of the coupled system,

$$\boldsymbol{b}_j - \sum_{i=1}^{J} \boldsymbol{T}_j\,\widetilde{\boldsymbol{H}}_{ij}\boldsymbol{b}_i = \boldsymbol{T}_j\widetilde{\boldsymbol{H}}_{sj}\boldsymbol{s}, \qquad j = 1, \ldots, J. \tag{15}$$

Let $D = JM$. The path from $i$ to $j$ occupies block $[\widetilde{\boldsymbol{H}}]_{ji} = \widetilde{\boldsymbol{H}}_{ij}$ in $\widetilde{\boldsymbol{H}} \in \mathbb{C}^{D \times D}$. Stack the $J$ blocks $\widetilde{\boldsymbol{H}}_{sj}$ vertically into the source matrix $\widetilde{\boldsymbol{H}}_s \in \mathbb{C}^{D \times M}$. For illumination $\nu = (a, i)$, column $\nu$ of $\boldsymbol{U} \in \mathbb{C}^{D \times P}$ is $\widetilde{\boldsymbol{H}}_s[a]\boldsymbol{s}_a[i]$, where $\widetilde{\boldsymbol{H}}_s[a]$ refers to TX site $a$. Its $j$th block $\boldsymbol{U}_{j\nu}$ gives the TX contribution at center $j$.

Stacking $\boldsymbol{a}_j[\nu]$ and $\boldsymbol{b}_j[\nu]$ over centers and illuminations gives $\boldsymbol{A}, \boldsymbol{B} \in \mathbb{C}^{D \times P}$. As shown in Fig. 2(b), $\boldsymbol{A} = \boldsymbol{U} + \widetilde{\boldsymbol{H}}\boldsymbol{B}$ combines the TX illumination with waves returning from the scatterers and their images. Substituting into $\boldsymbol{B} = \boldsymbol{T}\boldsymbol{A}$ yields

$$\begin{aligned} \boldsymbol{B} &= \boldsymbol{T}\boldsymbol{U} + \boldsymbol{T}\widetilde{\boldsymbol{H}}\boldsymbol{B}, \\ (\boldsymbol{I} - \boldsymbol{T}\widetilde{\boldsymbol{H}})\boldsymbol{B} &= \boldsymbol{T}\boldsymbol{U}. \end{aligned} \tag{16}$$

Here $\boldsymbol{I}$ is the identity. The first term $\boldsymbol{T}\boldsymbol{U}$ scatters the incident TX field and its ground reflection. Each further interaction propagates the outgoing waves via $\widetilde{\boldsymbol{H}}$ and scatters them via $\boldsymbol{T}$. We assume distinct centers above the ground, nonzero evaluation distances, and a nonsingular $\boldsymbol{I} - \boldsymbol{T}\widetilde{\boldsymbol{H}}$. The reference simulator solves (16) directly.

Once $\boldsymbol{B}$ is known, the scattered field at each RX follows by superposing the outgoing waves from all scatterers and their images. Let $\boldsymbol{R}_{\mathrm{rx}} \in \mathbb{C}^{3Q \times D}$ denote the receive operator. Its $3 \times M$ block maps the outgoing coefficients of scatterer $j$ to the three electric-field components at RX $r$,

$$[\boldsymbol{R}_{\mathrm{rx}}]_{rj} = \boldsymbol{V}^{(\mathrm{out})}(\boldsymbol{r}_r - \boldsymbol{r}_j) + \boldsymbol{V}^{(\mathrm{out})}(\boldsymbol{r}_r - \boldsymbol{r}_j^{\mathrm{im}})\boldsymbol{\Gamma}. \tag{17}$$

For illumination $\nu$, the scattered field at RX $r$ is therefore

$$\boldsymbol{E}_{\mathrm{scatter},r}[\nu] = \sum_{j=1}^{J} [\boldsymbol{R}_{\mathrm{rx}}]_{rj}\boldsymbol{b}_j[\nu].$$

Replacing $\boldsymbol{r}_j$ by $\boldsymbol{r}_s$ in (17) and applying the resulting block to $\boldsymbol{s}$ gives the background field in (1).

Stacking the scattered fields over all RXs and illuminations in configuration $\mathcal{S}$ and substituting the solution of (16) gives the forward map from the scene parameters $\eta = \{(\boldsymbol{r}_j, \boldsymbol{t}_j)\}_{j=1}^{J}$ to the vector radiomap,

$$\begin{aligned} \mathcal{F}_{\mathcal{S}}(\eta) &= \boldsymbol{R}_{\mathrm{rx}}(\mathcal{S})\boldsymbol{B}_{\mathcal{S}} \\ &= \boldsymbol{R}_{\mathrm{rx}}(\mathcal{S})(\boldsymbol{I} - \boldsymbol{T}\widetilde{\boldsymbol{H}})^{-1}\boldsymbol{T}\boldsymbol{U}_{\mathcal{S}}. \end{aligned} \tag{18}$$

With $J = 256$ and $N = L = 3$, we solve for $D = 7680$ complex outgoing coefficients per illumination and estimate $d = J(3 + 2M) = 16{,}128$ real parameters per scene.

The inverse in (18) combines paths with different numbers of scattering events. To separate their contributions, we use the Neumann series. When the spectral radius $\rho(\boldsymbol{T}\widetilde{\boldsymbol{H}})$ is less than one,

$$(\boldsymbol{I} - \boldsymbol{T}\widetilde{\boldsymbol{H}})^{-1} = \sum_{n=0}^{\infty} (\boldsymbol{T}\widetilde{\boldsymbol{H}})^n.$$

Writing $\boldsymbol{Y} = \mathcal{F}_{\mathcal{S}}(\eta)$ and omitting the configuration indices, we obtain

$$\begin{aligned} \boldsymbol{Y} = {} & \boldsymbol{R}_{\mathrm{rx}}\boldsymbol{T}\boldsymbol{U} + \boldsymbol{R}_{\mathrm{rx}}\boldsymbol{T}\widetilde{\boldsymbol{H}}\boldsymbol{T}\boldsymbol{U} \\ & + \boldsymbol{R}_{\mathrm{rx}}(\boldsymbol{T}\widetilde{\boldsymbol{H}})^2\boldsymbol{T}\boldsymbol{U} + \cdots. \end{aligned} \tag{19}$$

In this propagation graph [12], each additional factor $\boldsymbol{T}\widetilde{\boldsymbol{H}}$ represents propagation followed by scattering. The term indexed by $n$ contains $n + 1$ scattering events, with ground reflections included in the individual propagation operators. The diagonal blocks of $\widetilde{\boldsymbol{H}}$ account for returns to the same center via the ground.

For a fixed scene and wavelength, the scatterer responses $\boldsymbol{T}$ and the coupling matrix $\widetilde{\boldsymbol{H}}$ are common to all link configurations. We denote the coefficient matrix in (16) by $\boldsymbol{K} = \boldsymbol{I} - \boldsymbol{T}\widetilde{\boldsymbol{H}}$.

For a fixed RX set, let $\boldsymbol{S}_a$ collect the TX modal coefficient vectors at site $a$ as columns, and let $\boldsymbol{Y}_a$ collect the corresponding scattered fields. The site response $\boldsymbol{H}_a^{\mathrm{link}}(\eta)$ maps the TX modal coefficients to the scattered field at the RXs,

$$\begin{aligned} \boldsymbol{H}_a^{\mathrm{link}}(\eta) &= \boldsymbol{R}_{\mathrm{rx}}\boldsymbol{K}^{-1}\boldsymbol{T}\widetilde{\boldsymbol{H}}_s[a], \\ \boldsymbol{Y}_a &= \boldsymbol{H}_a^{\mathrm{link}}(\eta)\boldsymbol{S}_a. \end{aligned} \tag{20}$$

Moving an RX changes the corresponding rows of $\boldsymbol{R}_{\mathrm{rx}}$ and leaves the outgoing fields unchanged. Steering the beam changes the TX modal coefficients used to combine the columns of $\boldsymbol{H}_a^{\mathrm{link}}$. Moving the TX changes $\widetilde{\boldsymbol{H}}_s[a]$ itself. In all three cases the environment contributes the same operator $\boldsymbol{K}^{-1}\boldsymbol{T}$.

*Prediction beyond the measured beam responses.* At a measured TX, the span of the measured beam responses provides a reference for quantifying how much additional information the calibrated scene supplies.

At each measured site $a$, let $\boldsymbol{S}_a \in \mathbb{C}^{M \times 6}$ and $\boldsymbol{S}_a^{\mathrm{tar}} \in \mathbb{C}^{M \times 2}$ collect the TX modal coefficient vectors of the six measured beams and the two held-out beams, respectively. For a common set of $Q$ RXs, we suppress the dependence on $\eta$ in (20) and write the two field matrices as

$$\boldsymbol{X}_a = \boldsymbol{H}_a^{\mathrm{link}}\boldsymbol{S}_a, \qquad \boldsymbol{Z}_a = \boldsymbol{H}_a^{\mathrm{link}}\boldsymbol{S}_a^{\mathrm{tar}}.$$

Linearity gives $\boldsymbol{H}_a^{\mathrm{link}}\boldsymbol{S}_a\boldsymbol{c} = \boldsymbol{X}_a\boldsymbol{c}$ for any $\boldsymbol{c} \in \mathbb{C}^6$. The coefficients synthesizing a beam in the measured span therefore recover its entire radiomap, including multiple scattering.

In our experiments, $\boldsymbol{S}_a^{\mathsf{H}}\boldsymbol{S}_a^{\mathrm{tar}} = \boldsymbol{0}$, so neither held-out beam can be synthesized from the six measured beams. Propagation, however, need not preserve this orthogonality. The inner products between the two sets of received fields are

$$\boldsymbol{X}_a^{\mathsf{H}}\boldsymbol{Z}_a = \boldsymbol{S}_a^{\mathsf{H}}(\boldsymbol{H}_a^{\mathrm{link}})^{\mathsf{H}}\boldsymbol{H}_a^{\mathrm{link}}\boldsymbol{S}_a^{\mathrm{tar}},$$

which can be nonzero. We therefore quantify the overlap in the received fields directly.

At each site, we approximate $\boldsymbol{Z}_a$ by $\boldsymbol{X}_a\boldsymbol{D}_a$, where a single matrix $\boldsymbol{D}_a \in \mathbb{C}^{6 \times 2}$ combines the six responses across all RXs and field components. The least-squares choice $\boldsymbol{D}_a^{\star} = \boldsymbol{X}_a^{\dagger}\boldsymbol{Z}_a$ gives the orthogonal projection $\boldsymbol{P}_a\boldsymbol{Z}_a$, where $\boldsymbol{P}_a = \boldsymbol{X}_a\boldsymbol{X}_a^{\dagger}$ and $\dagger$ denotes the Moore–Penrose inverse. Thus

$$\boldsymbol{Z}_a = \boldsymbol{P}_a\boldsymbol{Z}_a + (\boldsymbol{I} - \boldsymbol{P}_a)\boldsymbol{Z}_a.$$

The first component can be reproduced exactly by linear combinations of the six responses. The second is orthogonal to every such combination. Its energy determines the minimum NMSE attainable by this class of predictors over all measured TX sites in a scene,

$$\begin{aligned} e_{\mathrm{span}} &= \frac{\sum_a \min_{\boldsymbol{D}_a} \|\boldsymbol{Z}_a - \boldsymbol{X}_a\boldsymbol{D}_a\|_{\mathrm{F}}^2}{\sum_a \|\boldsymbol{Z}_a\|_{\mathrm{F}}^2} \\ &= \frac{\sum_a \|(\boldsymbol{I} - \boldsymbol{P}_a)\boldsymbol{Z}_a\|_{\mathrm{F}}^2}{\sum_a \|\boldsymbol{Z}_a\|_{\mathrm{F}}^2}. \end{aligned} \tag{21}$$

This oracle uses the true target fields to fit $\boldsymbol{D}_a$. When we evaluate at new RXs, we also supply the oracle with the true responses of the six measured beams at those locations. These additional fields enter only the evaluation after calibration.

Equation (21) measures the energy fraction outside the response span. To determine how accurately a calibrated scene predicts this component, we project its prediction error onto the same orthogonal complement. Let $\widehat{\boldsymbol{Z}}_a$ denote the predicted fields and let $e$ be their aggregate NMSE over the same sites and RXs. For $e_{\mathrm{span}} > 0$, normalizing by the energy of the orthogonal component gives

$$e_{\perp} = \frac{\sum_a \|(\boldsymbol{I} - \boldsymbol{P}_a)(\widehat{\boldsymbol{Z}}_a - \boldsymbol{Z}_a)\|_{\mathrm{F}}^2}{\sum_a \|(\boldsymbol{I} - \boldsymbol{P}_a)\boldsymbol{Z}_a\|_{\mathrm{F}}^2} \leq \frac{e}{e_{\mathrm{span}}}. \tag{22}$$

The inequality follows because projection cannot increase the squared error. Every linear mixture satisfies $(\boldsymbol{I} - \boldsymbol{P}_a)\boldsymbol{X}_a\boldsymbol{D}_a = \boldsymbol{0}$ and hence has $e_{\perp} = 1$. Thus, if $e < e_{\mathrm{span}}$, the predictor reduces the squared error on this component by at least a fraction $1 - e/e_{\mathrm{span}}$ relative to predicting zero.

Moving the TX from $a$ to $a'$ changes $\widetilde{\boldsymbol{H}}_s[a]\boldsymbol{s}$ to $\widetilde{\boldsymbol{H}}_s[a']\boldsymbol{s}$ even for identical TX modal coefficients. The new illumination can make weakly constrained modes important to the target field. We next quantify this dependence on the measured and target links.

## *D. Local Predictability of Unmeasured Links*

A survey constrains prediction through the scene perturbations that it reveals. We compare the field changes induced by a common perturbation under the measured and target configurations. Varying one modal coefficient isolates the roles of illumination and reception. Allowing all positions and responses to vary jointly then gives a criterion for stable prediction to first order.

*Effect of one scattering coefficient.* Hold the scatterer positions fixed and change the response of mode $m$ at scatterer $i$ from $t_\alpha$ to $t_\alpha + \epsilon$, where $\alpha = (i - 1)M + m$ is the global mode index and $\epsilon \in \mathbb{C}$. We also write $\alpha = (i, m)$ to identify the scatterer and mode. Under the diagonal model in (7), this changes the scattering matrix by $\Delta \boldsymbol{T} = \epsilon \boldsymbol{e}_\alpha \boldsymbol{e}_\alpha^{\mathsf{T}}$, where $\boldsymbol{e}_\alpha$ is the $\alpha$th coordinate vector in $\mathbb{C}^D$.

For either configuration, the fixed geometry leaves $\boldsymbol{U}$, $\widetilde{\boldsymbol{H}}$, and $\boldsymbol{R}_{\mathrm{rx}}$ unchanged. The total incident field can still change. A wave radiated by the perturbed mode can illuminate other scatterers and return to the original center. Denote the perturbed incident and outgoing coefficients by $\boldsymbol{A}'$ and $\boldsymbol{B}'$, and write $\Delta \boldsymbol{B} = \boldsymbol{B}' - \boldsymbol{B}$. Then

$$\boldsymbol{A}' = \boldsymbol{A} + \widetilde{\boldsymbol{H}} \Delta \boldsymbol{B}, \qquad \boldsymbol{B}' = (\boldsymbol{T} + \Delta \boldsymbol{T}) \boldsymbol{A}'.$$

Subtracting $\boldsymbol{B} = \boldsymbol{T}\boldsymbol{A}$ gives $\Delta \boldsymbol{B} = \boldsymbol{T} \widetilde{\boldsymbol{H}} \Delta \boldsymbol{B} + \Delta \boldsymbol{T} \boldsymbol{A}'$. Collecting the terms propagated through the original scene yields

$$\boldsymbol{K}\, \Delta \boldsymbol{B} = \epsilon \boldsymbol{e}_\alpha \boldsymbol{e}_\alpha^{\mathsf{T}} (\boldsymbol{A} + \widetilde{\boldsymbol{H}} \Delta \boldsymbol{B}). \tag{23}$$

The right-hand side represents an additional source at mode $\alpha$. Its amplitude under each illumination is the change in the coefficient times the *perturbed* incident amplitude at that mode. Retaining this dependence makes (23) exact for finite $\epsilon$ whenever both systems are nonsingular.

To evaluate the returning wave, let

$$\beta_\alpha = \boldsymbol{e}_\alpha^{\mathsf{T}} \widetilde{\boldsymbol{H}} \boldsymbol{K}^{-1} \boldsymbol{e}_\alpha.$$

A unit source at mode $\alpha$ induces outgoing waves $\boldsymbol{K}^{-1} \boldsymbol{e}_\alpha$ throughout the original scene. The translation $\widetilde{\boldsymbol{H}}$ carries these waves back to the centers, and $\boldsymbol{e}_\alpha^{\mathsf{T}}$ selects the incident amplitude that returns to the same mode. This complex return coefficient includes the ground reflection and all interactions with the other scatterers. Using $\Delta \boldsymbol{B} = \epsilon \boldsymbol{K}^{-1} \boldsymbol{e}_\alpha \boldsymbol{A}'_{\alpha,:}$ in the expression for $\boldsymbol{A}'$ gives

$$\boldsymbol{A}'_{\alpha,:} = \boldsymbol{A}_{\alpha,:} + \epsilon \beta_\alpha \boldsymbol{A}'_{\alpha,:}.$$

Here the colon selects all illuminations. Solving for this row gives

$$\boldsymbol{A}'_{\alpha,:} = \frac{\boldsymbol{A}_{\alpha,:}}{1 - \epsilon \beta_\alpha}. \tag{24}$$

For configuration $\mathcal{S}$, the change at the RXs is $\Delta \boldsymbol{Y}_{\mathcal{S}} = \boldsymbol{R}_{\mathrm{rx}}(\mathcal{S}) \Delta \boldsymbol{B}_{\mathcal{S}}$. Substitution of (24) gives

$$\Delta \boldsymbol{Y}_{\mathcal{S}} = \frac{\epsilon}{1 - \epsilon \beta_\alpha} \underbrace{(\boldsymbol{R}_{\mathrm{rx}}(\mathcal{S}) \boldsymbol{K}^{-1})_{:,\alpha}}_{\text{reception}} \underbrace{(\boldsymbol{A}_{\mathcal{S}})_{\alpha,:}}_{\text{excitation}}. \tag{25}$$

The $1 \times P$ row on the right gives the amplitude and phase with which each TX–beam pair excites the mode. It includes the fields scattered back to the center as well as the initial illumination. The $3Q \times 1$ column gives the field at all RXs due to a unit source in that mode, including the radiation it induces at other centers.

Thus every illumination produces the same spatial and polarization pattern of field change, scaled by its own complex excitation and a common factor $\epsilon/(1 - \epsilon \beta_\alpha)$. Even with multiple scattering, the field change due to one modal coefficient has rank at most one. This structure separates two physical causes of a weak measured response. A mode may receive little incident energy, or the deployed RXs may collect little of the field it radiates.

The Frobenius norm of an outer product equals the product of the two vector norms. We therefore define the sensitivity of configuration $\mathcal{S}$ to mode $\alpha$ as

$$g_{\mathcal{S},\alpha} = \left\| (\boldsymbol{R}_{\mathrm{rx}}(\mathcal{S}) \boldsymbol{K}^{-1})_{:,\alpha} \right\|_2 \left\| (\boldsymbol{A}_{\mathcal{S}})_{\alpha,:} \right\|_2. \tag{26}$$

For an infinitesimal change, $g_{\mathcal{S},\alpha}$ gives the field change per unit change in $t_\alpha$. For a finite change, (25) gives

$$\|\Delta \boldsymbol{Y}_{\mathcal{S}}\|_{\mathrm{F}} = \left| \frac{\epsilon}{1 - \epsilon \beta_\alpha} \right| g_{\mathcal{S},\alpha}.$$

For a given mode, the return coefficient depends only on the scene at the operating wavelength. Hence the same perturbation produces the same scalar factor under both configurations. For $\epsilon \neq 0$ and $g_{\mathcal{O},\alpha} > 0$, this factor cancels, giving

$$\frac{\|\Delta \boldsymbol{Y}_{\mathrm{tar}}\|_{\mathrm{F}}}{\|\Delta \boldsymbol{Y}_{\mathrm{meas}}\|_{\mathrm{F}}} = \frac{g_{\mathcal{Q},\alpha}}{g_{\mathcal{O},\alpha}}. \tag{27}$$

A large ratio in (27) identifies a mode whose coefficient error has a disproportionately large effect on the target field. The ratio concerns absolute field changes prior to the energy normalization in (2). For a fixed RX set, the reception column in (25) is common to the two configurations. For each mode with $g_{\mathcal{O},\alpha} > 0$, the ratio then depends only on excitation,

$$\frac{\|\Delta \boldsymbol{Y}_{\mathrm{tar}}\|_{\mathrm{F}}}{\|\Delta \boldsymbol{Y}_{\mathrm{meas}}\|_{\mathrm{F}}} = \frac{\left\| (\boldsymbol{A}_{\mathcal{Q}})_{\alpha,:} \right\|_2}{\left\| (\boldsymbol{A}_{\mathcal{O}})_{\alpha,:} \right\|_2}.$$

The vulnerability of the prediction to this coefficient error is then governed by the change in total excitation at the mode. In particular, a TX with a weak direct path to a scatterer may still excite it strongly through neighboring scatterers.

The two factors in (26) suggest different ways to improve a survey. Additional RXs can collect radiation missed by the original array. If $\boldsymbol{A}_{\alpha,:} = \boldsymbol{0}$ across all measured illuminations, however, changing $t_\alpha$ leaves every outgoing coefficient unchanged by (23)–(24). Even complete spatial sampling under these illuminations then gives no information about $t_\alpha$. A new TX position can excite this mode and make its response relevant to prediction.

This ambiguity also depends on the scattering model. Let $\boldsymbol{A}_{i,\mathrm{meas}}$ collect the incident rows at center $i$. Any $\Delta \boldsymbol{T}_i$ satisfying $\Delta \boldsymbol{T}_i \boldsymbol{A}_{i,\mathrm{meas}} = \boldsymbol{0}$ preserves the outgoing solution in (16). For unrestricted responses, such changes exist whenever the incident subspace has dimension below $M$. Under (7), an individual diagonal entry can change without affecting the outgoing coefficients precisely when its incident row vanishes.

*Joint changes in positions and responses.* A displacement changes the propagation phase. An error in a complex scattering coefficient can compensate for that phase change on some links while reinforcing it on others. To account for such combinations, let $\boldsymbol{\xi} \in \mathbb{R}^d$ collect the positions in wavelengths and the real and imaginary parts of the diagonal coefficients. We consider an interior point at which the forward map is smooth and $\boldsymbol{K}$ is nonsingular.

For a real direction $\boldsymbol{h}$, let $\delta$ denote the derivative along $\boldsymbol{\xi} + \tau \boldsymbol{h}$ at $\tau = 0$. Differentiating $\boldsymbol{A} = \boldsymbol{U} + \widetilde{\boldsymbol{H}} \boldsymbol{B}$ gives

$$\delta \boldsymbol{A} = \delta \boldsymbol{U} + (\delta \widetilde{\boldsymbol{H}}) \boldsymbol{B} + \widetilde{\boldsymbol{H}}\, \delta \boldsymbol{B}.$$

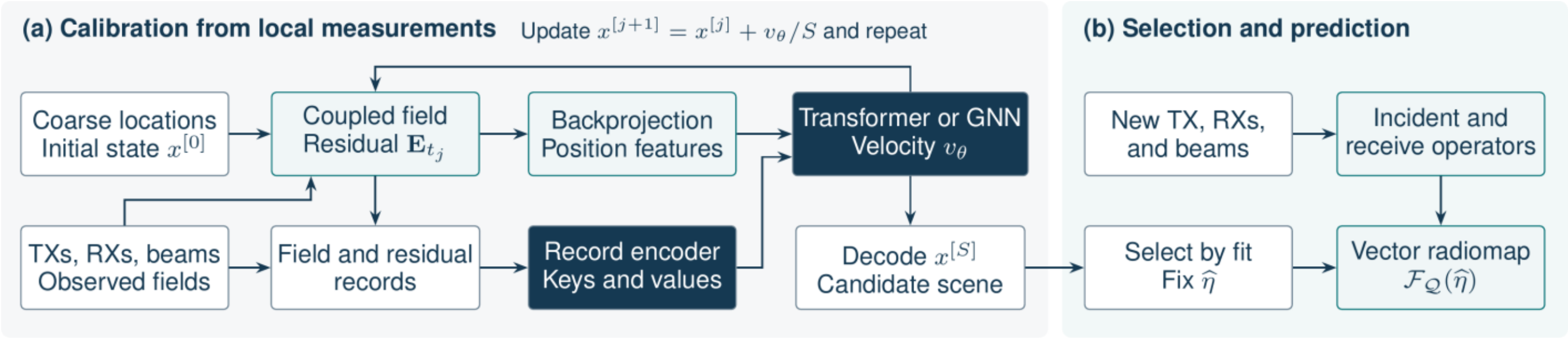

Fig. 3. Cross-scene calibration and prediction. The dark blocks share learned weights across environments. Each of four starts follows the loop in (a). We select the estimate with the smallest measured-field error. In (b), a change in link configuration leaves the scatterer positions and responses fixed.

Substituting this expression into $\delta\boldsymbol{B} = (\delta\boldsymbol{T})\boldsymbol{A} + \boldsymbol{T}\,\delta\boldsymbol{A}$ and differentiating the received field yield

$$\begin{aligned} \boldsymbol{K}\,\delta\boldsymbol{B} &= (\delta\boldsymbol{T})\boldsymbol{A} + \boldsymbol{T}(\delta\boldsymbol{U} + (\delta\widetilde{\boldsymbol{H}})\boldsymbol{B}), \\ \delta\boldsymbol{Y} &= (\delta\boldsymbol{R}_{\mathrm{rx}})\boldsymbol{B} + \boldsymbol{R}_{\mathrm{rx}}\,\delta\boldsymbol{B}. \end{aligned} \tag{28}$$

A location error affects three propagation paths. It changes the illumination from the TX through $\delta\boldsymbol{U}$, the coupling among centers and their images through $\delta\widetilde{\boldsymbol{H}}$, and the field reaching the RXs through $\delta\boldsymbol{R}_{\mathrm{rx}}$. A response error acts through $(\delta\boldsymbol{T})\boldsymbol{A}$. If only $t_\alpha$ varies, (28) recovers the first-order term of (25).

Let $\boldsymbol{J}_{\mathcal{S}}$ denote the Jacobian of the stacked real and imaginary parts of $\boldsymbol{Y}_{\mathcal{S}}$ with respect to $\boldsymbol{\xi}$, so that $\|\boldsymbol{J}_{\mathcal{S}}\boldsymbol{h}\|_2 = \|\delta\boldsymbol{Y}_{\mathcal{S}}\|_{\mathrm{F}}$. Write $\boldsymbol{J}_{\mathrm{meas}}$ and $\boldsymbol{J}_{\mathrm{tar}}$ for the two configurations. A direction in $\mathrm{ker}\boldsymbol{J}_{\mathrm{meas}}$ leaves the measured field unchanged to first order. Predictability depends on the response of the target field to those directions.

*Proposition 1.* At a fixed scene and for given measurement and target configurations, there exists a finite $c \geq 0$ such that

$$\|\boldsymbol{J}_{\mathrm{tar}}\boldsymbol{h}\|_2 \leq c\|\boldsymbol{J}_{\mathrm{meas}}\boldsymbol{h}\|_2 \quad \text{for all } \boldsymbol{h} \in \mathbb{R}^d \tag{29}$$

if and only if $\mathrm{ker}\boldsymbol{J}_{\mathrm{meas}} \subseteq \mathrm{ker}\boldsymbol{J}_{\mathrm{tar}}$. When this inclusion holds, the smallest such constant is

$$c_\star = \left\|\boldsymbol{J}_{\mathrm{tar}}\boldsymbol{J}_{\mathrm{meas}}^\dagger\right\|_2, \tag{30}$$

where the matrix norm is the spectral norm.

*Proof.* If (29) holds, $\boldsymbol{J}_{\mathrm{meas}}\boldsymbol{h} = \boldsymbol{0}$ implies $\boldsymbol{J}_{\mathrm{tar}}\boldsymbol{h} = \boldsymbol{0}$, proving necessity. Conversely, decompose $\boldsymbol{h}$ into its projection onto the row space of $\boldsymbol{J}_{\mathrm{meas}}$ and the remaining component,

$$\boldsymbol{h} = \boldsymbol{J}_{\mathrm{meas}}^\dagger\boldsymbol{J}_{\mathrm{meas}}\boldsymbol{h} + (\boldsymbol{I} - \boldsymbol{J}_{\mathrm{meas}}^\dagger\boldsymbol{J}_{\mathrm{meas}})\boldsymbol{h}.$$

The second term lies in $\mathrm{ker}\boldsymbol{J}_{\mathrm{meas}}$. Under the inclusion, it also lies in $\mathrm{ker}\boldsymbol{J}_{\mathrm{tar}}$. Hence

$$\boldsymbol{J}_{\mathrm{tar}}\boldsymbol{h} = (\boldsymbol{J}_{\mathrm{tar}}\boldsymbol{J}_{\mathrm{meas}}^\dagger)\boldsymbol{J}_{\mathrm{meas}}\boldsymbol{h},$$

which proves (29) with the constant in (30). To show minimality, take any admissible $c$ and set $\boldsymbol{h} = \boldsymbol{J}_{\mathrm{meas}}^\dagger\boldsymbol{z}$ in (29) for an arbitrary vector $\boldsymbol{z}$ in the measurement space. Since $\boldsymbol{J}_{\mathrm{meas}}\boldsymbol{J}_{\mathrm{meas}}^\dagger$ is an orthogonal projector,

$$\left\|\boldsymbol{J}_{\mathrm{tar}}\boldsymbol{J}_{\mathrm{meas}}^\dagger\boldsymbol{z}\right\|_2 \leq c\left\|\boldsymbol{J}_{\mathrm{meas}}\boldsymbol{J}_{\mathrm{meas}}^\dagger\boldsymbol{z}\right\|_2 \leq c\|\boldsymbol{z}\|_2.$$

Taking the supremum over unit vectors $\boldsymbol{z}$ gives $c_\star \leq c$. □

Define $\boldsymbol{P}_{\mathrm{meas}} = \boldsymbol{J}_{\mathrm{meas}}^\dagger\boldsymbol{J}_{\mathrm{meas}}$, the orthogonal projector onto the row space of $\boldsymbol{J}_{\mathrm{meas}}$. The target perturbation decomposes as

$$\begin{aligned} \boldsymbol{J}_{\mathrm{tar}}\boldsymbol{h} = {}& \underbrace{\boldsymbol{J}_{\mathrm{tar}}\boldsymbol{J}_{\mathrm{meas}}^\dagger(\boldsymbol{J}_{\mathrm{meas}}\boldsymbol{h})}_{\text{determined by the measured change}} \\ & + \underbrace{\boldsymbol{J}_{\mathrm{tar}}(\boldsymbol{I} - \boldsymbol{P}_{\mathrm{meas}})\boldsymbol{h}}_{\text{contribution of unobserved directions}}. \end{aligned}$$

The second term vanishes for every perturbation precisely under the null-space inclusion. In that case, $c_\star$ is the largest gain from a measured field change to a target field change. Full parameter recovery would also require the absence of unobserved directions in the scene itself. Prediction only requires that these directions leave the specified target unchanged to first order.

To relate this result to the individual modes, take $\boldsymbol{h}$ to vary only the real part of $t_\alpha$ at unit rate. By (25) and (26), the two derivative norms in (29) are $g_{\mathcal{Q},\alpha}$ and $g_{\mathcal{O},\alpha}$. Whenever $c_\star$ exists and the index set is nonempty,

$$c_\star \geq \max\nolimits_{\alpha:\, g_{\mathcal{O},\alpha}>0} \frac{g_{\mathcal{Q},\alpha}}{g_{\mathcal{O},\alpha}}. \tag{31}$$

A mode with $g_{\mathcal{O},\alpha} = 0 < g_{\mathcal{Q},\alpha}$ precludes a finite bound. Individual modal sensitivities provide only a lower bound because the measured contributions of joint perturbations can cancel while their target contributions remain nonzero.

For a small finite displacement $\boldsymbol{h}$ in parameter space, assume bounded second derivatives near the reference scene. Taylor expansion gives $\|\Delta\boldsymbol{Y}_{\mathcal{S}}\|_{\mathrm{F}} = \|\boldsymbol{J}_{\mathcal{S}}\boldsymbol{h}\|_2 + O(\|\boldsymbol{h}\|_2^2)$. Applying (29) to the linear terms yields

$$\|\Delta\boldsymbol{Y}_{\mathrm{tar}}\|_{\mathrm{F}} \leq c_\star\|\Delta\boldsymbol{Y}_{\mathrm{meas}}\|_{\mathrm{F}} + O(\|\boldsymbol{h}\|_2^2). \tag{32}$$

For comparison with the reported NMSEs, take the unperturbed fields as nonzero references and let $\hat{\eta}$ denote the perturbed scene. Dividing (32) by $\|\boldsymbol{Y}_{\mathrm{tar}}\|_{\mathrm{F}}$ gives

$$\sqrt{\mathcal{E}_{\mathcal{Q}}(\hat{\eta})} \leq c_\star \frac{\|\boldsymbol{Y}_{\mathrm{meas}}\|_{\mathrm{F}}}{\|\boldsymbol{Y}_{\mathrm{tar}}\|_{\mathrm{F}}} \sqrt{\mathcal{E}_{\mathcal{O}}(\hat{\eta})} + O(\|\boldsymbol{h}\|_2^2).$$

Thus the same local bound on absolute field changes can translate into different relative errors when the reference energies differ.

*Implications for measurement design and calibration.* Appending measurements preserves or increases $\|\boldsymbol{J}_{\mathrm{meas}}\boldsymbol{h}\|_2$ for every $\boldsymbol{h}$, so $c_\star$ for unnormalized fields cannot increase. A unitary change of beam basis at each measured site preserves all these norms and the fitting NMSE. Redistributing a fixed number of illuminations across sites can change the incident subspaces at the scatterers. Section IV-B evaluates this effect at a fixed measurement budget.

For calibration, (28) motivates joint position and response updates. The factorization in (25) connects each mode to the links that can inform its update. These two properties guide the design of the velocity networks in Section III.

# III. Cross-Scene Calibration via Conditional Flow Matching

Equation (25) maps a modal perturbation to a field change across links. We use this relation in reverse to learn a common calibration rule across scenes (Fig. 3). Both networks project the coupled field residual onto modal patterns. The *scatterer-centric Transformer* coordinates the resulting corrections across centers. The *propagation-centric heterogeneous GNN* additionally learns which excitation and reception paths to emphasize in both projection and attention.

## *A. A Conditional Flow for Scene Calibration*

Position and response errors can compensate on the measured links. Averaging the positions of several good fits can disrupt the propagation phases that produced them. We use each fit as a separate endpoint and train a velocity field by conditional flow matching (FM) [22]. The measured links and the residual at the current estimate guide the trajectory.

At flow time $t \in [0,1]$, each row of $x_t \in \mathbb{R}^{J \times (3+2M)}$ encodes the displacement of one center from its ISAC point and the real and imaginary parts of its modal coefficients. The decoder $\mathcal{D}$ restores the training scales, converts displacements in units of $0.1\lambda$ to physical offsets, and projects each onto its $1.5\lambda$ search ball. It forms complex coefficients using the mode-dependent standard deviations $\sigma_m$ in Section IV-A.

For a given scene and measurement configuration, we pair a random initial estimate $x_0$ with an endpoint $x_1$ obtained by fitting the scene offline, as detailed in Section III-E. Linear interpolation gives a training state and its target velocity,

$$x_t = (1-t)x_0 + t x_1, \qquad v_t^\star = \frac{x_1 - x_t}{1-t}, \quad 0 \le t < 1. \tag{33}$$

On the straight path $v_t^\star = x_1 - x_0$. The remaining-displacement expression in (33) also defines a corrective velocity at states visited off this path, as developed in Section III-E.

Let $v_\theta(x_t, t, \mathcal{C}_t)$ be the velocity predicted by a network with parameters $\theta$, where $\mathcal{C}_t$ contains the measurement information and the physical features at $x_t$. Extrapolating the current velocity over the remaining time gives the endpoint estimate

$$\tilde{x}_1 = x_t + (1-t)v_\theta(x_t, t, \mathcal{C}_t). \tag{34}$$

During training, the field at $\tilde{x}_1$ measures the consistency of the predicted velocity with the observations. During inference, the solver advances by only $v_\theta/S$ per step and reevaluates the velocity over $S$ steps. Before each update, it decodes the current state and computes the coupled field residual on the measured links,

$$\boldsymbol{E}_t = \boldsymbol{Y}_{\mathrm{meas}} - \mathcal{F}_{\mathcal{O}}(\mathcal{D}(x_t)). \tag{35}$$

The inner iteration in (54) solves for outgoing coefficients at fixed scene parameters. Applying $\boldsymbol{R}_{\mathrm{rx}}$ gives the predicted field. The outer flow step in (52) changes positions and responses, updating the propagation operators and phases for the next evaluation. The condition $\mathcal{C}_t$ contains the coarse points, measurement geometry, TX modal coefficients, measured fields, and both link and scatterer features derived from $\boldsymbol{E}_t$.

## *B. From Modal Sensitivity to Residual Backprojection*

The residual has one column per illumination and three rows per RX, whereas the unknowns are indexed by scatterer. We associate the residual with each center by matching it to the field patterns induced by changes in its modal coefficients.

*Field pattern of a modal perturbation.* At the current state, suppress the time and configuration indices. For mode $\alpha = (i, m)$, dividing (25) by $\epsilon$ and taking $\epsilon \to 0$ gives the coupled sensitivity $\boldsymbol{P}_\alpha^{\mathrm{full}}$. Differentiating the first term of (19) using $\partial \boldsymbol{T} / \partial t_\alpha = \boldsymbol{e}_\alpha \boldsymbol{e}_\alpha^{\mathsf{T}}$ gives the local sensitivity $\boldsymbol{P}_\alpha^{(1)}$. The two templates are

$$\begin{aligned} \boldsymbol{P}_\alpha^{\mathrm{full}} &= (\boldsymbol{R}_{\mathrm{rx}} \boldsymbol{K}^{-1})_{:,\alpha} \boldsymbol{A}_{\alpha,:}, \\ \boldsymbol{P}_\alpha^{(1)} &= [\boldsymbol{R}_{\mathrm{rx}}]_{:,\alpha} \boldsymbol{U}_{\alpha,:}. \end{aligned} \tag{36}$$

Both templates have the dimensions of $\boldsymbol{E}$ and include ground reflection. We retain multiple scattering in the residual to avoid attributing the omitted field to parameter errors. For backprojection, $\boldsymbol{P}_\alpha^{(1)}$ reuses the available excitation and receive operators without additional coupled solves. This approximation replaces $\boldsymbol{A}$ by $\boldsymbol{U}$ and $\boldsymbol{R}_{\mathrm{rx}} \boldsymbol{K}^{-1}$ by $\boldsymbol{R}_{\mathrm{rx}}$. Section IV-E quantifies its effect on the projections.

*Coherent backprojection.* At fixed positions, a complex correction $\zeta$ to $t_\alpha$ leaves a local residual $\boldsymbol{E} - \zeta \boldsymbol{P}_\alpha^{(1)}$. Define $\langle \boldsymbol{P}, \boldsymbol{E} \rangle_{\mathrm{F}} = \mathrm{tr}(\boldsymbol{P}^{\mathsf{H}} \boldsymbol{E})$, $z_\alpha = \langle \boldsymbol{P}_\alpha^{(1)}, \boldsymbol{E} \rangle_{\mathrm{F}}$, and $d_\alpha = \left\| \boldsymbol{P}_\alpha^{(1)} \right\|_{\mathrm{F}}^2$. For $d_\alpha > 0$, completing the square yields

$$\begin{aligned} \left\| \boldsymbol{E} - \zeta \boldsymbol{P}_\alpha^{(1)} \right\|_{\mathrm{F}}^2 &= \|\boldsymbol{E}\|_{\mathrm{F}}^2 - 2\Re\{\zeta^* z_\alpha\} + d_\alpha |\zeta|^2 \\ &= \|\boldsymbol{E}\|_{\mathrm{F}}^2 - \frac{|z_\alpha|^2}{d_\alpha} + d_\alpha \left| \zeta - \frac{z_\alpha}{d_\alpha} \right|^2. \end{aligned}$$

The best scalar correction is $\zeta_\alpha^\star = z_\alpha / d_\alpha$. Applying it in this single-mode fit reduces the squared error by $|z_\alpha|^2 / d_\alpha$. We use both quantities below.

Let $rc$ index the row for component $c \in \{1,2,3\}$ at RX $r$, and write $R_{rc,\alpha} = [\boldsymbol{R}_{\mathrm{rx}}]_{rc,\alpha}$. The template entry for illumination $\nu$ is $R_{rc,\alpha} U_{\alpha\nu}$. Expanding the inner product and grouping the contributions by illumination gives

$$z_{\alpha\nu} = U_{\alpha\nu}^* \sum_{r=1}^{Q} \sum_{c=1}^{3} R_{rc,\alpha}^* E_{rc,\nu}, \qquad z_\alpha = \sum_{\nu=1}^{P} z_{\alpha\nu}, \tag{37}$$

$$d_\alpha = \left( \sum_{\nu=1}^{P} |U_{\alpha\nu}|^2 \right) \left( \sum_{r=1}^{Q} \sum_{c=1}^{3} |R_{rc,\alpha}|^2 \right). \tag{38}$$

Here $*$ denotes complex conjugation. The inner sum in (37) matches the spatial and polarization pattern at the receivers. Multiplication by $U_{\alpha\nu}^*$ compensates the incident phase before coherent summation. Dividing by $d_\alpha$ normalizes the result by the squared sensitivity under single scattering.

When modal patterns overlap, different scalar fits can account for the same residual energy. For a residual component $\boldsymbol{E} = \sum_\beta \zeta_\beta \boldsymbol{P}_\beta^{(1)}$ in the template span,

$$\frac{z_\alpha}{d_\alpha} = \zeta_\alpha + \sum_{\beta \neq \alpha} \zeta_\beta \frac{\langle \boldsymbol{P}_\alpha^{(1)}, \boldsymbol{P}_\beta^{(1)} \rangle_{\mathrm{F}}}{d_\alpha}.$$

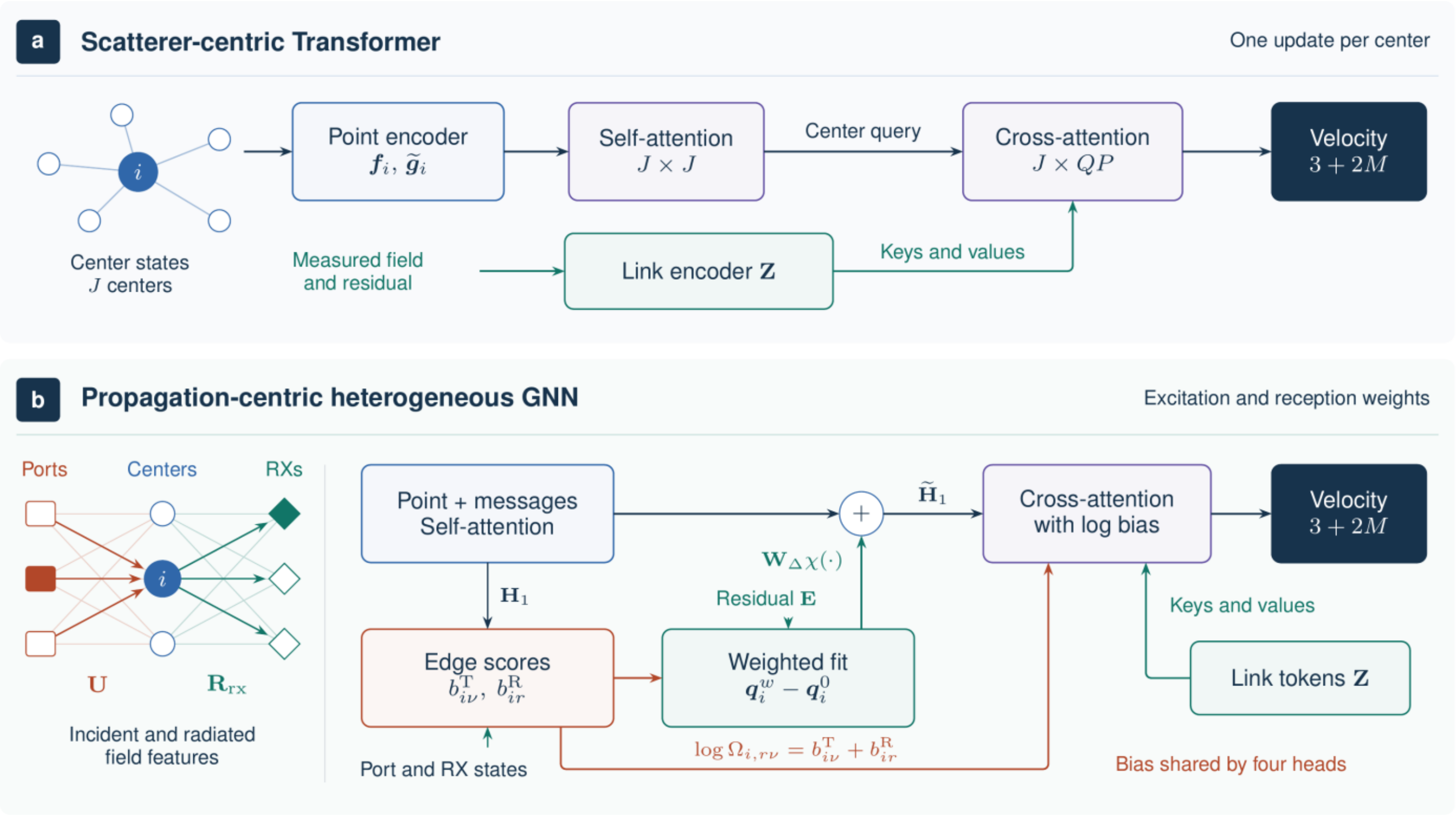

Fig. 4. One velocity evaluation. (a) The scatterer-centric Transformer uses each center as a query over measured links. (b) The propagation-centric GNN computes a weight for each port–center and center–RX pair. Their product weights the complex projection. Their log weights bias attention over the same links. The two rows show alternative solvers. The coupled VSW field is evaluated before either update.

The cross terms couple the inferred corrections even when the individual scattering matrices are diagonal. Their structure follows from the two propagation factors in (36). Define the excitation and reception vectors

$$\boldsymbol{p}_{\alpha}^{\mathrm{T}} = (\boldsymbol{U}_{\alpha,:})^{\mathsf{T}}, \qquad \boldsymbol{p}_{\alpha}^{\mathrm{R}} = [\boldsymbol{R}_{\mathrm{rx}}]_{:,\alpha}.$$

Since $\boldsymbol{P}_{\alpha}^{(1)} = \boldsymbol{p}_{\alpha}^{\mathrm{R}}(\boldsymbol{p}_{\alpha}^{\mathrm{T}})^{\mathsf{T}}$, the overlap between two modal templates satisfies

$$\begin{aligned}
&\langle \boldsymbol{P}_{\alpha}^{(1)}, \boldsymbol{P}_{\beta}^{(1)} \rangle_{\mathrm{F}} \\
&\quad = \left[(\boldsymbol{p}_{\alpha}^{\mathrm{T}})^{\mathsf{H}} \boldsymbol{p}_{\beta}^{\mathrm{T}}\right]\left[(\boldsymbol{p}_{\alpha}^{\mathrm{R}})^{\mathsf{H}} \boldsymbol{p}_{\beta}^{\mathrm{R}}\right].
\end{aligned}$$

This identity separates observability from discrimination. The diagonal term $d_{\alpha}$ measures how strongly a mode affects the field. The off-diagonal terms measure the extent to which another mode contributes to its scalar fit. Orthogonality on either propagation leg eliminates the corresponding cross term. The same identity holds for the coupled sensitivities upon replacing the two vectors by the excitation and reception factors in the first line of (36).

This structure motivates two complementary operations. The Transformer uses the projected residuals of other centers to coordinate the corrections. The GNN also adjusts the influence of each propagation leg before aggregating the modal contributions.

We normalize $z_{\alpha}$ by $D_{\alpha} = \sigma_m \max(d_{\alpha}, \epsilon_d \bar{d})$, where $\bar{d}$ is the mean energy over all $JM$ templates. The relative energy floor $\epsilon_d = 10^{-7}$ limits amplification of weakly observed modes. The map $\chi$ interleaves real and imaginary parts and applies $\mathrm{asinh}$ elementwise, giving $2M$ real features per center.

*Position sensitivity.* A coefficient change scales a modal template, whereas a displacement alters its relative phases and amplitudes across links. We use two position scores. The first evaluates the match at the current complex responses. The second sums the reductions in squared error obtained by fitting each mode independently. With $z_{im} = z_{\alpha}$, $d_{im} = d_{\alpha}$, and $\nabla_i$ taken with respect to $\boldsymbol{r}_i/\lambda$, define

$$\begin{aligned}
u_i &= \Re \sum_{m=1}^{M} t_{im}^{*} z_{im}, \qquad a_i = \sum_{m=1}^{M} \frac{|z_{im}|^2}{\max(d_{im}, \epsilon_{\mathrm{n}})}, \\
\boldsymbol{g}_i &= \frac{[(\nabla_i u_i)^{\mathsf{T}}, (\nabla_i a_i)^{\mathsf{T}}]^{\mathsf{T}}}{\max(\|\boldsymbol{E}\|_{\mathrm{F}}^2, \epsilon_{\mathrm{n}})}.
\end{aligned} \tag{39}$$

The absolute numerical floor $\epsilon_{\mathrm{n}} = 10^{-30}$ prevents division by zero. We hold $\boldsymbol{E}$ and the modal coefficients fixed while differentiating the scores. Both propagation paths enter through

$$\nabla_i (R_{rc,\alpha} U_{\alpha\nu}) = (\nabla_i R_{rc,\alpha}) U_{\alpha\nu} + R_{rc,\alpha} \nabla_i U_{\alpha\nu}.$$

Let $\boldsymbol{Y}_i^{(1)} = \sum_m t_{im} \boldsymbol{P}_{(i,m)}^{(1)}$ denote the first-order scattering contribution from center $i$. Then $u_i = \Re\langle \boldsymbol{Y}_i^{(1)}, \boldsymbol{E} \rangle_{\mathrm{F}}$. A displacement inducing $\delta \boldsymbol{Y}_i^{(1)}$ reduces the local squared error by $2\Re\langle \delta \boldsymbol{Y}_i^{(1)}, \boldsymbol{E} \rangle_{\mathrm{F}}$ to first order. Thus $2\nabla_i u_i$ is the negative gradient of the local squared error at zero displacement. It vanishes when the center’s coefficients are zero. The independently fitted score $a_i$ can still provide position information in this regime.

We divide the six derivatives by the residual energy as in (39), normalize each component by its training root mean square, and clip it to $[-8,8]$. The resulting vector $\tilde{\boldsymbol{g}}_i$ enters both networks through a separate linear projection.

## *C. Scatterer-Centric Transformer*

The Transformer [25], [26] in Fig. 4(a) uses one token per scatterer and one per measured link. The scatterer tokens coordinate corrections to overlapping modal patterns. The link tokens preserve observations that coherent summation combines into a single projection.

*Physical features of a scatterer.* We evaluate $\chi(z_\alpha/D_\alpha)$ twice for each mode. At the coarse ISAC points, setting all coefficients to zero yields a fixed projection of the measured field. At the current positions, the projection of $\boldsymbol{E}_t$ identifies the part of the field that the estimated scene has yet to explain.

The point vector $\boldsymbol{f}_i$ combines the ISAC coordinates, row $i$ of $x_t$, time $t$, both projections, and two fitting statistics. These are $\log(\mathcal{E}_{\mathcal{O}} + \epsilon_{\log})$ and its change since the preceding step (initially zero), with $\epsilon_{\log} = 10^{-12}$ to keep the logarithm finite. Coordinates are normalized by fixed length scales of 50, 75, and 60 m for scatterers, TXs, and RXs, respectively. For $M = 30$, $\boldsymbol{f}_i$ has 189 entries. With width $h = 128$ and SiLU activation $\psi(u) = u/(1 + \exp(-u))$, the point encoder gives

$$\boldsymbol{\beta}_i = \boldsymbol{W}_f \boldsymbol{f}_i + \boldsymbol{c}_f + \boldsymbol{W}_g \widetilde{\boldsymbol{g}}_i, \tag{40}$$

$$\boldsymbol{h}_i^0 = \boldsymbol{W}_p \psi(\boldsymbol{\beta}_i) + \boldsymbol{c}_p. \tag{41}$$

Here $\boldsymbol{W}_f \in \mathbb{R}^{h \times 189}$, $\boldsymbol{W}_g \in \mathbb{R}^{h \times 6}$, and $\boldsymbol{W}_p \in \mathbb{R}^{h \times h}$ are learned matrices, and $\boldsymbol{c}_f, \boldsymbol{c}_p \in \mathbb{R}^h$ are learned biases. The same encoder acts on every scatterer. We stack the transposed tokens as the rows of $\boldsymbol{H}_0 \in \mathbb{R}^{J \times h}$.

*Coordination and link retrieval.* The overlap terms in Section III-B depend on the field patterns of other centers. Self-attention lets each scatterer use the states and projected residuals of all centers when assigning corrections. The VSW solver separately accounts for the physical exchange of waves among centers in (35).

The coherent sum in (37) does not retain the distribution of contributions over illuminations and receivers. Cross-attention therefore uses the updated scatterer state to retrieve individual link observations.

The record for link $(r, \nu)$ with $\nu = (a, b)$ contains the normalized TX and RX coordinates, $\boldsymbol{s}_a[b]$, and the measured and residual fields divided by their common scale $s_y$. We take $s_y$ as the RMS magnitude of $\boldsymbol{Y}_{\mathrm{meas}}$ with a numerical floor of $10^{-20}$. We retain the absolute field level through $\log(s_y)/s_{\log}$, with feature scale $s_{\log} = 10$. Separating real and imaginary parts yields 79 real entries. Two linear layers separated by SiLU and followed by layer normalization (LN) produce the link tokens $\boldsymbol{Z}_{r\nu}$, stacked in $\boldsymbol{Z} \in \mathbb{R}^{QP \times h}$. With $\mathcal{N}$ denoting row-wise LN, the updates are

$$\begin{aligned} \boldsymbol{H}_1 &= \boldsymbol{H}_0 + \mathrm{SelfAttn}(\mathcal{N}(\boldsymbol{H}_0)), \\ \boldsymbol{H}_2 &= \boldsymbol{H}_1 + \mathrm{CrossAttn}(\mathcal{N}(\boldsymbol{H}_1), \boldsymbol{Z}). \end{aligned} \tag{42}$$

Each layer uses four heads of width $d_{\mathrm{h}} = h/4 = 32$. In cross-attention, a head obtains query $\boldsymbol{q}_i$ from row $i$ of $\mathcal{N}(\boldsymbol{H}_1)$ and key $\boldsymbol{k}_{r\nu}$ and value $\boldsymbol{v}_{r\nu}$ from $\boldsymbol{Z}_{r\nu}$. Scaling the dot product by $1/\sqrt{d_{\mathrm{h}}}$ controls its variance as the head width changes [25]. The head returns

$$\begin{aligned} \ell_{i,r\nu} &= \frac{\boldsymbol{q}_i^{\mathsf{T}} \boldsymbol{k}_{r\nu}}{\sqrt{d_{\mathrm{h}}}}, \qquad \alpha_{i,r\nu} = \mathrm{softmax}_{r,\nu}(\ell_{i,r\nu}), \\ \boldsymbol{o}_i &= \sum_{r=1}^{Q} \sum_{\nu=1}^{P} \alpha_{i,r\nu} \, \boldsymbol{v}_{r\nu}. \end{aligned} \tag{43}$$

The softmax spans all $QP$ links for each scatterer. Self-attention instead obtains queries, keys, and values from $\mathcal{N}(\boldsymbol{H}_0)$ and normalizes over $J$ centers. Each layer projects the concatenated head outputs back to $h$ dimensions. LN and two linear layers separated by SiLU map each row of $\boldsymbol{H}_2$ to three displacement velocities and $2M$ modal velocities for (52).

Equation (43) assigns scores to complete links. The factorization in (36) further identifies which links share a propagation path. A common illumination affects all RXs, and a common reception pattern affects all beams. We exploit these dependencies explicitly in the graph model.

## *D. Propagation-Centric Heterogeneous GNN*

Equation (25) separates the field change of one mode into excitation and reception factors. For a given center, links with the same TX–beam pair share the excitation path, and links with the same RX share the reception path. We use this structure to learn how much each observation should influence that center’s update.

*Factorization of the propagation relations.* We represent these shared paths by a heterogeneous graph with three types of nodes, as shown in Fig. 4(b). A port represents a TX–beam pair $\nu$, a center represents scatterer $i$, and an RX node represents receiver $r$. Each port connects to every center, and each center connects to every RX. The port–center edges describe excitation and the center–RX edges describe reception. The coupled VSW model accounts for the waves exchanged among scatterers when computing the residual in (35).

For the update of center $i$, the graph assigns a positive weight $w_{i\nu}^{\mathrm{T}}$ to each excitation and $w_{ir}^{\mathrm{R}}$ to each reception. Stack these weights in $\boldsymbol{w}_i^{\mathrm{T}} \in \mathbb{R}^P$ and $\boldsymbol{w}_i^{\mathrm{R}} \in \mathbb{R}^Q$, respectively. We use their outer product as a prior on the relevance of the measured links to that center,

$$\boldsymbol{\Omega}_i = \boldsymbol{w}_i^{\mathrm{R}} (\boldsymbol{w}_i^{\mathrm{T}})^{\mathsf{T}}, \qquad \Omega_{i,r\nu} = w_{ir}^{\mathrm{R}} w_{i\nu}^{\mathrm{T}}. \tag{44}$$

The factorization in (25) is exact for a change in one modal coefficient. Equation (44) adopts the same separation as a modeling choice for the influence of observations. The physical sensitivity is complex and specific to each mode. The learned prior $\boldsymbol{\Omega}_i$ is real and shared across the $M$ modes and three field components of a scatterer. Each mode retains its own phase and amplitude in the fit. At full coverage, $P + Q = 1{,}752$ edge scores determine the prior over $QP = 41{,}472$ links per center.

*Messages and edge weights.* To retain the variation of $z_{\alpha\nu}$ across illuminations, we encode each port contribution before aggregating its message at the scatterer [31].

For each mode, let $\widetilde{U}_{\alpha\nu}$ denote $U_{\alpha\nu}$ divided by its RMS magnitude over the $P$ ports. The message input $\boldsymbol{e}_{i\nu}^{\mathrm{msg}}$ contains $\chi(Pz_{\alpha\nu}/D_\alpha)$ and $\log(1 + |\widetilde{U}_{\alpha\nu}|^2)$ for all $M$ modes, followed by the unit vector from the TX to the center. The factor $P$ makes the mean of the complex inputs before compression equal to $z_\alpha/D_\alpha$. With $M = 30$, the three groups contribute 60, 30, and 3 real entries. A shared multilayer perceptron $\phi$ with a 64-unit SiLU hidden layer maps the 93 entries to $h = 128$ features. We add the mean message to the point embedding $\boldsymbol{\beta}_i$ of (40),

$$
\begin{aligned}
\boldsymbol{m}_i &= \frac{1}{P}\sum_{\nu=1}^{P} \phi\,(\boldsymbol{e}_{i\nu}^{\mathrm{msg}}), \\
\boldsymbol{h}_i^0 &= \boldsymbol{W}_p \psi(\boldsymbol{\beta}_i + \boldsymbol{m}_i) + \boldsymbol{c}_p.
\end{aligned}
\tag{45}
$$

This nonlinear aggregation retains information about the distribution of port contributions beyond their coherent sum. Self-attention in (42) then produces $\boldsymbol{H}_1$.

The port and RX encoders represent the two endpoints of a measured link. The port encoder maps the scaled TX coordinates and the real and imaginary parts of the TX modal coefficients to a 128-dimensional vector. We average these vectors over the beams of the same TX, apply LN to the mean, add it to each beam vector, and apply LN again. Each port thus retains its beam pattern and information common to its TX site.

At RX $r$, we use an embedding of its position as a query over the $P$ illuminations. For each illumination, we add to the link token $\boldsymbol{Z}_{r\nu}$ separate linear projections of the port state and of $\chi(\widehat{\boldsymbol{E}}_{\mathrm{scatter},r}[\nu]/s_y)$, where $\widehat{\boldsymbol{E}}_{\mathrm{scatter},r}[\nu]$ is the current predicted field. Four-head attention over these records, a residual connection to the position embedding, and LN yield the RX state. The graph can thus assess one RX using its measured and predicted responses under several illuminations.

We also supply the VSW propagation features of each edge. On a transmit edge, we replace the 60 entries derived from $z_{\alpha\nu}$ in the message input by $\chi(\widetilde{U}_{\alpha\nu})$ over the modes. The remaining energy and direction features are unchanged. The message in (45) therefore describes agreement with the residual, while the edge features describe how the port illuminates the center.

On a receive edge, let $P_{ircm} = |R_{rc,\alpha}|^2$ for $\alpha = (i, m)$. For each mode we sum $P_{ircm}$ over $c$, divide by the mean of that sum over RXs, and apply $\log(1 + \cdot)$. We append the three component energy fractions $\sum_m P_{ircm} / \sum_{c',m} P_{irc'm}$, the unit vector from the center to the RX, and the logarithm of one plus their distance in meters. This gives $30 + 3 + 3 + 1 = 37$ entries. We set a normalized feature to zero when its denominator vanishes.

Let $a \in \{\mathrm{T}, \mathrm{R}\}$ index the excitation and reception edges, with $j = \nu$ or $j = r$, respectively. Write $\boldsymbol{h}_i$ for the normalized center state from $\boldsymbol{H}_1$, $\boldsymbol{u}_j^a$ for the neighboring node state, and $\boldsymbol{e}_{ij}^a$ for the edge features. For each side, $\boldsymbol{Q}_a$ and $\boldsymbol{K}_a$ project the node states to a common dimension $d_{\mathrm{e}}$, and $\phi_a$ maps the edge features to a scalar through a 64-unit SiLU layer. The edge score and its bounded log weight are

$$
\begin{aligned}
s_{ij}^a &= \frac{(\boldsymbol{Q}_a \boldsymbol{h}_i)^{\mathsf{T}} (\boldsymbol{K}_a \boldsymbol{u}_j^a)}{\sqrt{d_{\mathrm{e}}}} + \phi_a(\boldsymbol{e}_{ij}^a), \\
b_{ij}^a &= b_{\max} \frac{s_{ij}^a}{1 + |s_{ij}^a|}.
\end{aligned}
\tag{46}
$$

The factor $1/\sqrt{d_{\mathrm{e}}}$ scales the node dot product as in (43), with edge projection dimension $d_{\mathrm{e}} = 32$. The softsign function bounds $|b_{ij}^a|$ by $b_{\max}$. We set $b_{\max} = \log 2$ so that $w_{ij}^a = \exp(b_{ij}^a)$ lies in $(1/2, 2)$, with unit weight at zero score. Thus either edge can attenuate or amplify a link by at most a factor of two while preserving its phase.

*Propagation-weighted residual backprojection.* For mode $\alpha = (i, m)$, the graph controls the influence of individual links by minimizing the weighted residual energy

$$
\sum_{r,c,\nu} \Omega_{i,r\nu} \left| E_{rc,\nu} - \zeta R_{rc,\alpha} U_{\alpha\nu} \right|^2
$$

over the complex correction $\zeta$ at fixed edge weights. Substitution of (44) gives

$$
\begin{aligned}
z_\alpha^w &= \sum_{\nu} w_{i\nu}^{\mathrm{T}} U_{\alpha\nu}^* \sum_{r,c} w_{ir}^{\mathrm{R}} R_{rc,\alpha}^* E_{rc,\nu}, \\
d_\alpha^w &= \left( \sum_{\nu} w_{i\nu}^{\mathrm{T}} |U_{\alpha\nu}|^2 \right) \left( \sum_{r,c} w_{ir}^{\mathrm{R}} |R_{rc,\alpha}|^2 \right).
\end{aligned}
\tag{47}
$$

For $d_\alpha^w > 0$, the unique minimizer is $\zeta_w = z_\alpha^w / d_\alpha^w$. The conjugated VSW factors align the phases. The real weights set the influence of the aligned observations on the fit.

The factorized weights act directly on the two overlaps identified in Section III-B. For center $i$, define $\boldsymbol{W}_i^{\mathrm{T}} = \mathrm{diag}(\boldsymbol{w}_i^{\mathrm{T}})$ and $\boldsymbol{W}_i^{\mathrm{R}} = \mathrm{diag}(\boldsymbol{w}_i^{\mathrm{R}}) \otimes \boldsymbol{I}_3$, where the Kronecker product assigns the same RX weight to all three components. The contribution of mode $\beta$ to the weighted matched response for $\alpha$ per unit coefficient change under the local model is

$$
\begin{aligned}
&\sum_{r,c,\nu} \Omega_{i,r\nu} \, (R_{rc,\alpha} U_{\alpha\nu})^* R_{rc,\beta} U_{\beta\nu} \\
&\quad = \left[ (\boldsymbol{p}_\alpha^{\mathrm{T}})^{\mathsf{H}} \boldsymbol{W}_i^{\mathrm{T}} \boldsymbol{p}_\beta^{\mathrm{T}} \right] \left[ (\boldsymbol{p}_\alpha^{\mathrm{R}})^{\mathsf{H}} \boldsymbol{W}_i^{\mathrm{R}} \boldsymbol{p}_\beta^{\mathrm{R}} \right].
\end{aligned}
$$

Setting $\beta = \alpha$ recovers $d_\alpha^w$. For distinct modes, port weights modify the excitation overlap shared by all receivers, while RX weights modify the reception overlap shared by all ports. The graph can thus change how a residual is attributed to overlapping patterns using only $P + Q$ weights per center.

To isolate the change in the fitted coefficient, write $\zeta_0 = z_\alpha / d_\alpha$ for the unweighted fit, $P_{rc,\nu} = R_{rc,\alpha} U_{\alpha\nu}$ for one template entry, and $F_{rc,\nu} = E_{rc,\nu} - \zeta_0 P_{rc,\nu}$ for the residual left by that fit. Its inner product with the template vanishes. Subtracting the two normal equations therefore gives

$$
\zeta_w - \zeta_0 = \frac{\sum_{r,c,\nu} (\Omega_{i,r\nu} - 1) P_{rc,\nu}^* F_{rc,\nu}}{d_\alpha^w}.
$$

A common weight on all links leaves the solution unchanged. The same is true of arbitrary positive weights when the residual follows a single template exactly. Only the phase-aligned residual left by the unweighted fit contributes to the change. This motivates passing the difference between projections to the network.

To retain the scaling of Section III-B, define

$$
q_\alpha^w = \frac{z_\alpha^w}{D_\alpha^w}, \qquad D_\alpha^w = \sigma_m \max(d_\alpha^w, \epsilon_d \bar{d}^w),
$$

where $\bar{d}^w$ is the mean of the weighted energies over all $JM$ modes. Let $q_\alpha^0 = z_\alpha / D_\alpha$ denote the projection with unit weights at the same state. Stack the $M$ values for center $i$ into $\boldsymbol{q}_i^w$ and $\boldsymbol{q}_i^0$. For $\boldsymbol{h}_{1i}$ equal to row $i$ of $\boldsymbol{H}_1$ written as a column, we form

$$\widetilde{\boldsymbol{h}}_{1i} = \boldsymbol{h}_{1i} + \boldsymbol{W}_{\Delta}\chi(\boldsymbol{q}_i^w - \boldsymbol{q}_i^0). \tag{48}$$

We subtract the complex projections before applying $\chi$. The learned matrix $\boldsymbol{W}_{\Delta} \in \mathbb{R}^{h \times 2M}$ maps their difference into the center representation. Unit weights give a zero increment. Stacking the updated rows gives $\widetilde{\boldsymbol{H}}_1$, which supplies the queries for cross-attention.

*A shared propagation prior for link attention.* Equation (47) combines observations coherently but discards their individual contributions. To retain access to the links that determined the fit, we use $\boldsymbol{\Omega}_i$ a second time as a prior on the attention weights. The prior preserves the relative emphasis on excitation and reception paths across both operations, while the content score adapts the preference to each head.

For each head, we compute the content score $\tilde{\ell}_{i,r\nu}$ as in (43), using a query from $\mathcal{N}(\widetilde{\boldsymbol{H}}_1)$ and keys from $\boldsymbol{Z}$. Since $\log\Omega_{i,r\nu} = b_{i\nu}^{\mathrm{T}} + b_{ir}^{\mathrm{R}}$, adding these two log weights to the score gives

$$\begin{aligned} \alpha_{i,r\nu}^{\mathrm{G}} &= \mathrm{softmax}_{r,\nu}(\tilde{\ell}_{i,r\nu} + b_{i\nu}^{\mathrm{T}} + b_{ir}^{\mathrm{R}}) \\ &= \frac{\exp(\tilde{\ell}_{i,r\nu})\,\Omega_{i,r\nu}}{\sum_{r',\nu'} \exp(\tilde{\ell}_{i,r'\nu'})\,\Omega_{i,r'\nu'}}. \end{aligned} \tag{49}$$

For equal content scores, two links have the same relative weights in attention and in the least-squares objective. The prior is shared across heads, but the final attention need not be separable. At fixed center and head, let $\delta_r = \tilde{\ell}_{i,r\nu} - \tilde{\ell}_{i,r\nu'}$ denote the content-score difference between ports $\nu$ and $\nu'$. Equation (49) implies

$$\frac{\alpha_{i,r\nu}^{\mathrm{G}}\alpha_{i,r'\nu'}^{\mathrm{G}}}{\alpha_{i,r\nu'}^{\mathrm{G}}\alpha_{i,r'\nu}^{\mathrm{G}}} = \exp(\delta_r - \delta_{r'}). \tag{50}$$

The RX factor cancels within each beam ratio and the port factor cancels across RXs. Thus for a given query the prior preserves the variation of relative beam preference across receivers. The weighted projection also changes the query through (48). We add the projected head outputs to $\widetilde{\boldsymbol{H}}_1$ and apply the same row-wise velocity head as in Section III-C.

## *E. Training and Prediction on New Links*

*Multiple fitted endpoints per measurement configuration.* We use four disjoint groups of four TXs in each of 100 training scenes. The coarse ISAC point cloud in each scene has an RMS position error of $0.20\lambda$ relative to the true scatterer centers. For each of the resulting 400 measurement configurations, we run Adam [32] from four random starts. Each start adds an independent displacement field with an RMS magnitude of $0.03\lambda$ to the same ISAC points. We draw the real and imaginary parts of each scattering coefficient independently from a zero-mean Gaussian distribution with standard deviation 0.01. During optimization, each center remains within $1.5\lambda$ of its ISAC point.

At each update, Adam uses all eight beams per site and 518 RXs from a shuffled pool of 1,728. The learning rates are 0.004 for positions in wavelengths and 0.002 for each real and imaginary coefficient component. We retain the optimizer moments across 100 single-scattering updates and 20 coupled updates. Every 20 updates, we evaluate the coupled field at 432 separate validation RXs for the same TXs. The checkpoint with the lowest validation NMSE in each run supplies one endpoint, yielding 1,600 endpoints.

Only the offline fits in training scenes use the two additional beams per TX and the validation RXs. The velocity network receives beams 1–6 from each TX at 1,728 RXs. Its four training endpoints share the same measured inputs and ISAC points.

*Sampling and replay of intermediate states.* We pair each fitted endpoint with a fresh start $x_0$ drawn independently from the same initialization distribution. Errors in the predicted velocity cause trajectories to leave the straight path $x_t^{\mathrm{lin}} = (1-t)x_0 + tx_1$. Such deviations change the propagation phases and hence the feedback at subsequent steps. We therefore include states visited by an earlier solver from the paired start, a procedure termed *replay*. For a visited state $x_t = x_t^{\mathrm{lin}} + e_t$, (33) gives

$$v_t^{\star} = (x_1 - x_0) - e_t/(1-t).$$

The second term corrects the accumulated deviation over the remaining time. We recompute all physical features at the visited state.

For each configuration we partition the eight times $t = j/8$, $j = 0, \ldots, 7$, into consecutive pairs, one per endpoint. Three endpoints contribute interpolated states. The fourth contributes replay states at indices $(2,3)$, $(4,5)$, or $(6,7)$ in rotation across configurations. The final training set contains 2,400 interpolated and 800 replay states, shuffled into 200 batches of 16.

*Velocity supervision and field consistency.* Let $\delta v = v_\theta(x_t, t, \mathcal{C}_t) - v_t^{\star}$ have blocks $\delta v_p$ and $\delta v_T$ for positions and modal responses. By (33) and (34), the endpoint error for both interpolation and replay is

$$\tilde{x}_1 - x_1 = (1-t)\delta v.$$

The network uses all 1,728 RXs. For the field loss, we sample 48 RXs without replacement for the first state of each shuffled batch. For component $c \in \mathcal{I}_E = \{x, y, z\}$, let $\boldsymbol{Y}_c, \widetilde{\boldsymbol{Y}}_c \in \mathbb{C}^{48 \times 24}$ be the measured and predicted endpoint fields at these RXs over all input illuminations. We minimize

$$\begin{aligned} \mathcal{L}_v &= \sum_{a \in \{p,T\}} \omega_a\, \mathrm{MSE}(\delta v_a), \\ \mathcal{L} &= \mathcal{L}_v + \frac{\mu_{\mathrm{F}}}{|\mathcal{I}_E|} \sum_{c \in \mathcal{I}_E} \frac{\|\widetilde{\boldsymbol{Y}}_c - \boldsymbol{Y}_c\|_{\mathrm{F}}^2}{\|\boldsymbol{Y}_c\|_{\mathrm{F}}^2}. \end{aligned} \tag{51}$$

Each MSE averages over the batch, scatterers, and entries within its block. We set $\omega_p = \omega_T = 1/2$ to balance positions and responses despite their different dimensions. Averaging $|\mathcal{I}_E| = 3$ separately normalized errors gives each field component equal weight. A preliminary Transformer sweep gave $\mu_{\mathrm{F}} = 0.1$.

*Relation to the field Jacobian.* Let $\boldsymbol{y}_c$ stack the real and imaginary entries of $\boldsymbol{Y}_c$, and let $\mathcal{G}_c(x)$ return the corresponding predicted vector after decoding. At a differentiable endpoint, the chain rule gives $\boldsymbol{J}_{c,x} = \boldsymbol{S}_c \boldsymbol{J}_{\mathrm{meas}} \boldsymbol{D}_1$, where $\boldsymbol{D}_1$ maps state increments to physical parameter increments at $x_1$, and $\boldsymbol{S}_c$ selects the sampled entries of component $c$. Writing $\boldsymbol{\rho}_c =$ $\mathcal{G}_c(x_1) - \boldsymbol{y}_c$ and $\boldsymbol{e}_v = \mathrm{vec}(\delta v)$ for the sampled state, we obtain

$$\mathcal{G}_c(\tilde{x}_1) - \boldsymbol{y}_c \simeq \boldsymbol{\rho}_c + (1-t)\boldsymbol{J}_{c,x}\boldsymbol{e}_v.$$

The offline fit can leave a residual $\boldsymbol{\rho}_c$ even at zero velocity error. For an exact fit, the leading auxiliary term in (51) is

$$\frac{\mu_{\mathrm{F}}(1-t)^2}{|\mathcal{I}_E|} \sum_{c \in \mathcal{I}_E} \frac{\boldsymbol{e}_v^{\mathsf{T}} \boldsymbol{J}_{c,x}^{\mathsf{T}} \boldsymbol{J}_{c,x} \boldsymbol{e}_v}{\|\boldsymbol{y}_c\|_2^2}.$$

The quadratic form emphasizes joint errors that perturb the sampled fields. Position and response errors can partly compensate in the field, while the velocity term penalizes both blocks separately. Training differentiates through the nonlinear endpoint calculation without unrolling a full trajectory.

TABLE I
VELOCITY NETWORK TRAINING SCHEDULE

| Stage | Updates | Backbone | Relations |
| --- | --- | --- | --- |
| Common initialization | 5,400 | See text | — |
| Separate backbone training | 1,200 | $10^{-4}$ | — |
| Relation initialization | 200 | Frozen | $10^{-4}$ |
| Joint training | 600 | $10^{-5}$ | $10^{-4}$ |
| Fine-tuning | 400 | $5 \times 10^{-6}$ | $5 \times 10^{-5}$ |

*Training the two velocity networks.* Table I lists update counts and initial learning rates. Common training starts with 3,000 straight-path updates on 68 scenes, followed by 1,200 updates with replay and 1,200 more after expansion to 100 scenes. The respective learning rates start at $3 \times 10^{-4}$, $10^{-4}$, and $10^{-4}$. Batch size increases from 12 to 16 after 4,200 updates. Separate training then yields the Transformer (254,527 parameters) and a backbone with port messages (45).

The last three stages apply to the GNN. The TX and RX encoders, edge scores, and projection update add 158,850 parameters to the 268,863 of the message backbone. Zero initialization of the query matrices and final edge-score layers in (46) sets all weights to unity. Both the increment in (48) and the attention bias in (49) thus vanish, preserving the backbone velocity at initialization.

We train the new modules first, then jointly optimize and fine-tune all 427,713 parameters with the same replay states. Each stage resets AdamW [33] moments and uses cosine decay to 30%, 10%, and 10% of the initial rates, respectively. Weight decay is $10^{-4}$ and we clip the gradient norm at one.

*Calibration and reuse in a new scene.* For each new scene, we freeze the network weights and training scales. For the numerical integration, let $x^{[j]}$ denote the state at $t_j = j/S$. Starting from each of four independent initializations, we integrate the velocity field by

$$x^{[j+1]} = x^{[j]} + S^{-1} v_\theta(x^{[j]}, t_j, \mathcal{C}_{t_j}), \quad 0 \le j < S. \tag{52}$$

Direct prediction uses $S = 64$ steps from each of $N_{\mathrm{init}} = 4$ starts. Decoding gives candidates $\eta^{(b)}$. We select one on the measured links for all target predictions,

$$b^\star = \mathrm{argmin}_{1 \le b \le N_{\mathrm{init}}} \mathcal{E}_{\mathcal{O}}(\eta^{(b)}), \quad \widehat{\boldsymbol{Y}}_{\mathrm{tar}} = \mathcal{F}_{\mathcal{Q}}(\eta^{(b^\star)}). \tag{53}$$

Ties go to the earliest start. A new RX requires only new rows of $\boldsymbol{R}_{\mathrm{rx}}$ applied to the outgoing coefficients. A new illumination requires solving for new coefficients with the same $\boldsymbol{K}$. Both operations reuse the selected scene.

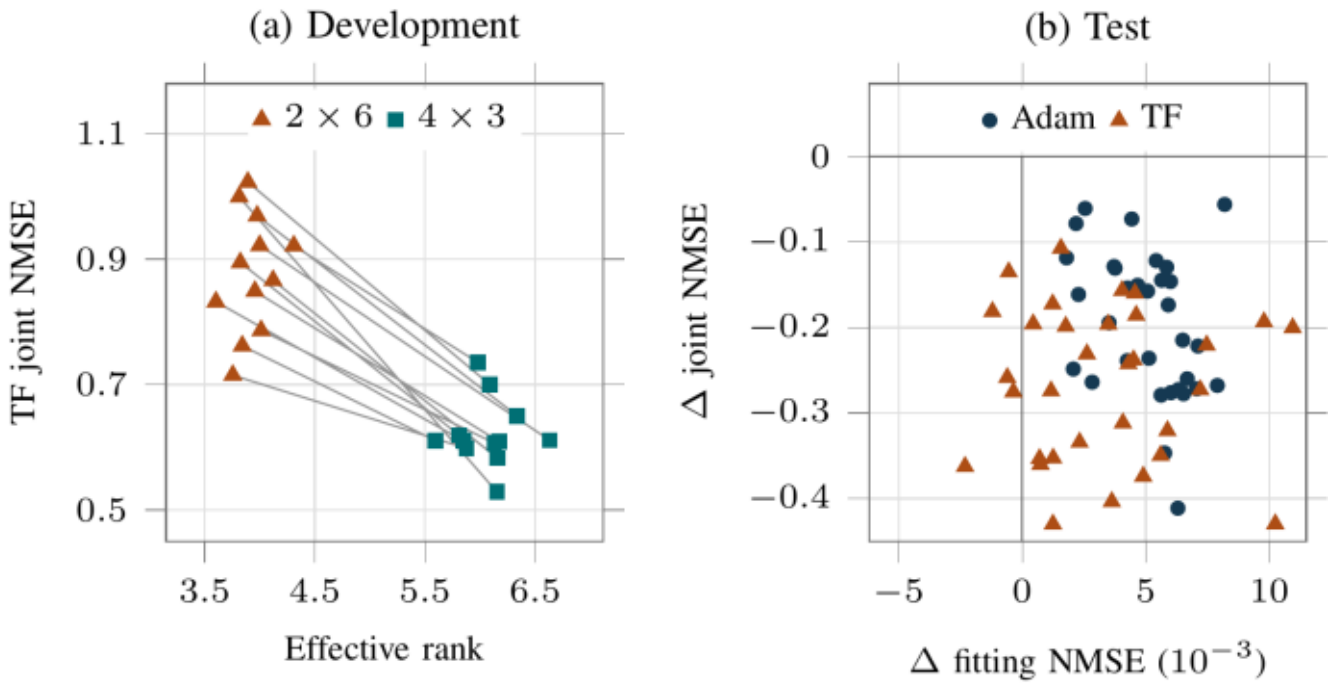

Fig. 5. Reallocation of 12 illuminations at 384 RXs. (a) Each line connects the two allocations in one development scene. The horizontal coordinate is the median of (55) over scatterers. (b) Changes in test NMSE for Adam and the Transformer (TF), computed as four sites minus two. A point in the lower right indicates a worse fit and better prediction.

*Coupled evaluation and computational cost.* One step of (52) contains an inner iteration at fixed scene parameters. Starting with the first scattering term $\boldsymbol{B}^{(0)} = \boldsymbol{T}\boldsymbol{U}$, we compute

$$\boldsymbol{B}^{(n+1)} = \boldsymbol{T}\boldsymbol{U} + \boldsymbol{T}\widetilde{\boldsymbol{H}}\boldsymbol{B}^{(n)}. \tag{54}$$

Here $n$ counts scattering iterations. Each iteration adds one order of the Neumann expansion in (19). For $D = JM$, $N_{\mathrm{it}}$ dense iterations cost $O(N_{\mathrm{it}} D^2 P)$, and a receive or backprojection contraction costs $O(3QDP)$. The GNN computes both projections in (48). Its factorization uses $J(P + Q)$ edge scores for $JQP$ link weights. Each RX also attends to its $P$ port records. Both networks use $O(JQPh)$ operations for center-to-link attention at width $h$. The factorization thus controls how observations share a prior while keeping the individual links available to the attention heads.

# IV. SIMULATION RESULTS

We vary the measurements at fixed target links, then the target links at fixed scene estimates. Paired starts distinguish candidate quality from selection effects.

## *A. Simulation Setup and Evaluation Protocol*

*Scenes and observations.* We draw 100 training, 12 development, 48 validation, and 32 test scenes independently from the same propagation model. We use development scenes for controlled studies and validation scenes for GNN selection. The simulator supplies the complex scattered field in (1) directly, with the same phase reference across measured links. At test time the frozen networks receive the coarse geometry and coherent scattered fields on the measured links.

At 1 GHz ($\lambda \simeq 0.30$ m), we place 256 scatterers above a PEC plane [Fig. 1]. Each of $4 \times 4 \times 2$ cells in $[-30{,}30]^2 \times [10{,}30]$ $\mathrm{m}^3$ contains eight random centers at least 1 m from its faces and 2 m apart. Generation and calibration use $N = L = 3$, giving 16,128 real unknowns from three coordinates and $M = 30$ complex coefficients per center. For degree $\ell$, the independent zero-mean Gaussian real and imaginary parts have standard deviation $\sigma_m = 0.035(0.75)^{\ell-1}$.

The 24 candidate TXs have horizontal radii of 72–78 m and heights of 12–24 m. We randomly rotate a uniform azimuth grid and perturb each direction by up to $5^\circ$. QR factorization of an independent complex Gaussian matrix per TX gives eight orthonormal beam vectors. Four sites about $90^\circ$ apart transmit beams 1–6. We reserve a fifth for prediction.

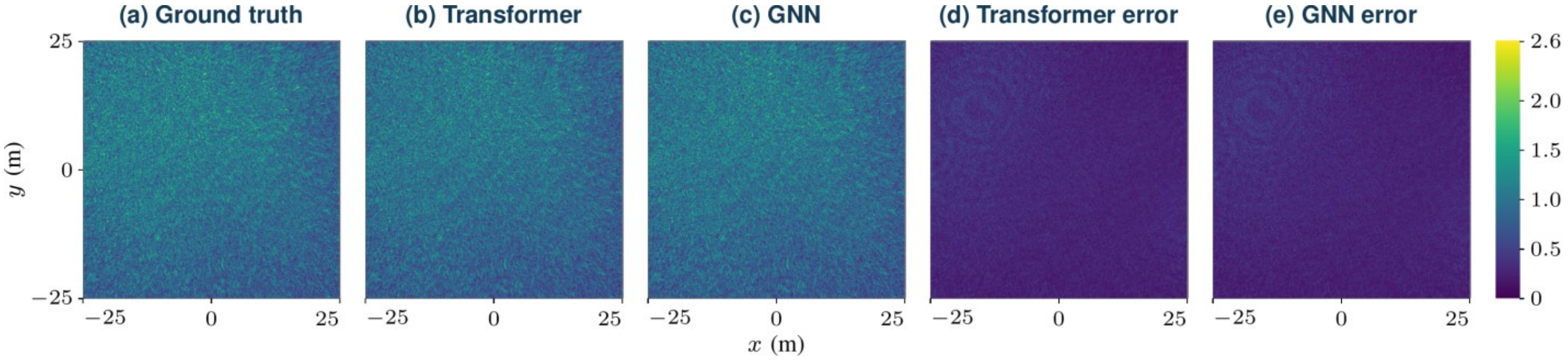

Fig. 6. Scattered field over a $50 \times 50$ $\mathrm{m}^2$ slice at $z = 3$ m for beam 7 of the new TX in Fig. 1. Panels (a)–(c) show the field magnitude and panels (d) and (e) show the norm of the complex vector difference from the reference. Each 10-cm cell displays a local RMS value divided by the RMS reference magnitude over the full slice. All five panels use the same linear color scale.

*Measured and target links.* In each of three 1-m height bands centered at 3, 5, and 7 m, we sample a $120 \times 120$ $\mathrm{m}^2$ area independently on $24 \times 24$ and $12 \times 12$ stratified grids. This yields 1,728 measured and 432 new RXs. Measurement sets are nested (96, 384, or 1,728 RXs), with *full coverage* denoting 1,728 RXs and 24 illuminations. We call (2) on measured links the *fitting NMSE*. The *joint NMSE* uses the same 864 target field vectors per scene across all surveys, from beams 7 and 8 at the fifth TX to all new RXs.

*Field evaluation and initial states.* We generate reference fields by solving (16) in double precision. Calibration uses seven iterations of (54) with single-precision coupling products and relative tolerance $\|\boldsymbol{KB} - \boldsymbol{TU}\|_{\mathrm{F}} / \|\boldsymbol{TU}\|_{\mathrm{F}} \leq 2 \times 10^{-6}$. All methods share the same ISAC points ($0.20\lambda$ RMS error, about 6 cm) and four starts drawn as in Section III-E.

*Per-scene Adam* uses only test-scene measurements. It retains moments across 100 single-scattering and 20 coupled steps, cycling through shuffled batches of 96 RXs with all measured beams. Position and coefficient learning rates are 0.004 and 0.002 in the units of Section III-E. We project displacements onto the $1.5\lambda$ search balls.

*Direct FM* takes 64 steps for the Transformer (TF) and GNN. The refined Transformer (TF+Adam) takes eight flow steps and 20 coupled Adam steps with fresh moments per candidate. All methods select by (53) on the full measurement set.

*Paired evaluation.* Before scoring, we fixed the 32 test scenes, measurements, starts, and Transformer–Adam comparison at 384 RXs and 24 illuminations. The subsequent GNN comparison reuses the full-coverage Transformer predictions. Unless stated otherwise, we report median linear NMSE over these scenes. Relative reductions compare medians, whereas paired improvements are medians of within-scene differences. Pointwise 95% percentile intervals use 20,000 paired bootstrap resamples of scenes, keeping each scene's starts together.

## *B. Illumination Diversity at a Fixed Measurement Budget*

With 384 RXs and 12 illuminations (4,608 field vectors), we compare two TXs sending six beams each with four TXs sending three each. Sites 1 and 3 (median separation $177.6^\circ$) retain beams 1–3. Sites 2 and 4 each transmit beams 1–3 in the four-site layout, giving successive azimuth gaps of $80.3^\circ$–$99.8^\circ$.

Fixing the RXs and fifth-site targets isolates excitation in (26). At the true scene, only the incident fields change the modal sensitivities because the reception patterns remain fixed.

TABLE II
MEDIAN NMSE BY ILLUMINATION LAYOUT

| | Per-scene Adam | | Transformer | |
|---|---|---|---|---|
| TXs × beams | Fit | Joint | Fit | Joint |
| $2 \times 6$ | 0.0327 | 0.6441 | 0.0851 | 0.8800 |
| $4 \times 3$ | 0.0377 | 0.4456 | 0.0872 | 0.6126 |
| $4 \times 6$ | 0.0344 | 0.2099 | 0.0872 | 0.3753 |

Both methods improve prediction in all 32 test scenes at fixed budget (Table II). Four sites reduce median joint NMSE by 30.4% for the Transformer and 30.8% for Adam. The Transformer's median paired improvement is 0.2505, with a 95% interval of $[0.1995, 0.3207]$. In 15 scenes, the smallest azimuth gap between the target TX and the measured sites is unchanged. The median paired improvement in this retrospectively identified subset is 0.1963.

Reallocation raises fitting NMSE yet lowers joint NMSE for 27 Transformer and all 32 Adam estimates [Fig. 5(b)]. The two surveys have different measured fields and normalization energies but identical target links.

To examine the illumination at the scatterers, we use the true fields available in simulation. Let $s_j$ denote the singular values of the $M \times P$ incident matrix $\boldsymbol{A}_{i,\mathrm{meas}}$ at center $i$. With $p_j = s_j^2 / \sum_h s_h^2$, define the effective rank

$$r_i = \exp\left(-\sum_{j:p_j>0} p_j \log p_j\right). \tag{55}$$

This scale-invariant rank measures how widely incident energy spreads across excitation patterns. The median over centers rises in every development scene [Fig. 5(a)]. Its median across scenes increases from 3.92 to 6.11. The paired interval for the change in total incident energy includes zero. Greater illumination diversity can affect both individual sensitivities in (26) and modal overlaps in Section III-B.

*Additional beams and receivers.* Adding beams 4–6 at all four sites appends rows to the measurement Jacobian. The Transformer's median fitting NMSE still rounds to 0.0872, yet

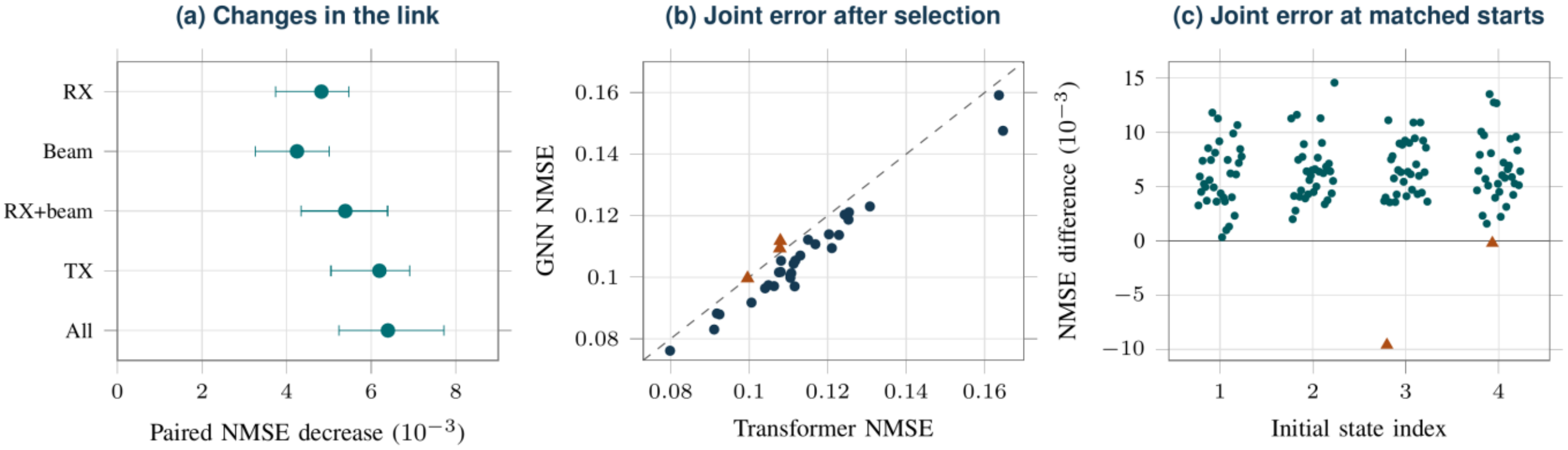

Fig. 7. Paired prediction errors on 32 test scenes. (a) Median of the within-scene NMSE differences (Transformer minus GNN) and 95% scene-bootstrap intervals for the five new-link configurations in Table III. (b) Joint error after independent selection by fitting error. Each point denotes one scene. (c) Joint error differences at the same initial state, with horizontal offsets for visibility. Positive differences favor the GNN. Triangles in (b) and (c) indicate lower error with the Transformer.

joint NMSE falls from 0.6126 to 0.3753. Both solvers improve on the targets in all 32 scenes.

At 384 RXs and $4 \times 6$ illuminations, Adam achieves 0.2099 versus 0.3753 for the Transformer. Increasing coverage to 1,728 RXs improves both methods in every scene. The resulting survey serves as the common input for the link comparisons below.

## *C. Reuse of One Calibrated Scene Across Links*

Table III evaluates seven link configurations with one fixed estimate per method selected at full coverage by (53). The first two rows report fitting errors over all RXs and a subset of 96 used to isolate excitation changes.

TABLE III
MEDIAN NMSE ACROSS LINK CONFIGURATIONS

| Evaluated links | | | Direct FM | | Optimization | |
|---|---|---|---|---|---|---|
| TXs | RXs | Beams | TF | GNN | Adam | TF+Adam |
| Original | 1,728 | 1–6 | 0.0642 | 0.0610 | 0.0378 | 0.0438 |
| Original | 96 | 1–6 | 0.0637 | 0.0609 | 0.0383 | 0.0436 |
| Original | 432 | 1–6 | 0.0924 | 0.0864 | 0.0545 | 0.0559 |
| Original | 96 | 7–8 | 0.0811 | 0.0770 | 0.0506 | 0.0521 |
| Original | 432 | 7–8 | 0.1005 | 0.0942 | 0.0605 | 0.0591 |
| New | 96 | 1–6 | 0.1089 | 0.1030 | 0.0681 | 0.0668 |
| New | 432 | 7–8 | 0.1106 | 0.1049 | 0.0700 | 0.0700 |

*Change of reception.* Under beams 1–6 at the measured TXs, moving the RXs changes only $\boldsymbol{R}_{\mathrm{rx}}$ in (18). Applying the new receive operator to the stored outgoing coefficients gives median NMSEs of 0.0924 and 0.0864 for the Transformer and GNN at 432 new RXs.

*Change of beam at a measured TX.* For beams 7 and 8, the oracle in (21) uses the true fields of all eight beams at the new RXs to fit one complex mixing matrix per TX across RXs and components. The median optimal NMSE is 0.1890, compared with 0.1005 for the Transformer and 0.0942 for the GNN. Each network outperforms the mixture in 31 of 32 scenes. Adam does so in all 32.

Every such mixture misses the component orthogonal to the six responses, even with access to their values at the new RXs. By (22), the fraction of squared error removed on this component is at least $1 - e/e_{\mathrm{span}}$. The median of this bound is 48.9% for the Transformer and 52.1% for the GNN.

*Change of TX.* A new site changes the translation to every scatterer and has its own beam basis. For the fifth TX, beams 7 and 8, and 432 new RXs, the median joint NMSE is 0.1106 for the Transformer and 0.1049 for the GNN. Per-scene Adam and TF+Adam both reach 0.0700 to four decimal places.

Figure 6 shows the scattered field for beam 7 at the fifth TX in the development scene of Fig. 1. Both networks reproduce the high-field region in the upper left. The error maps use complex vector differences to reveal phase errors even at matching amplitudes. On the original 5-cm grid, the three-component NMSEs are 0.0953 for the Transformer and 0.0904 for the GNN.

## *D. Propagation Relations and Candidate Selection*

We compare the two trained networks at full coverage with identical measurements, ISAC points, and four starts per scene. Each network takes 64 steps per start and selects by (53) once for all targets.

The GNN lowers median NMSE in all five unmeasured configurations [Fig. 7(a)]. With only the RXs changed, its median error is 6.51% below that of the Transformer. At the 96 common RXs, the reductions are 5.12% for new beams at the original TXs and 5.46% for the fifth TX with its own beams. In 28 of 32 scenes, the same GNN estimate improves on the Transformer in all five configurations.

TABLE IV
JOINT NMSE BEFORE AND AFTER SELECTION

| | | Selected candidate | | |
|---|---|---|---|---|
| Model | Mean over starts | Mean | Median | 90th pct. |
| Transformer | 0.11790 | 0.11312 | 0.11062 | 0.12541 |
| Heterogeneous GNN | 0.11164 | 0.10665 | 0.10486 | 0.12104 |

For joint changes, the GNN improves on the Transformer in 29 scenes [Fig. 7(b)]. Median joint NMSE falls by 5.21%, with a 95% paired bootstrap interval of $[1.23,8.86]$.

Most of this gain precedes selection. The GNN improves 126 of 128 matched starts [Fig. 7(c)] and lowers the average error over the four starts in every scene. The difference in mean joint NMSE is 0.00626 before selection and 0.00648 afterward (Table IV).

All three reversals occur among the eight scenes in which the networks select different starts. The fitting criterion ranks candidates using the measured illumination, while the target can emphasize other modes, as illustrated by (27).

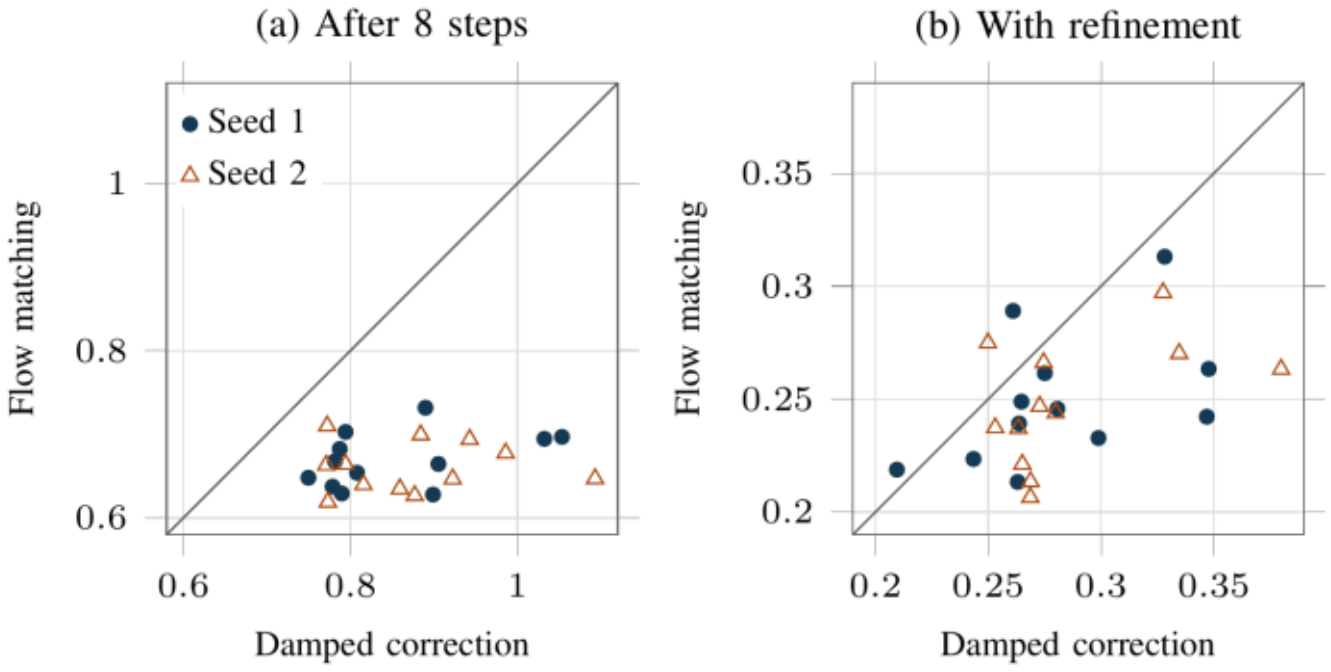

Fig. 8. Joint NMSE for FM and damped correction ($\alpha = 0.5$) with matched initialization and 1,200 updates. Each point pairs a development scene and seed after (a) eight steps and (b) 20 further coupled Adam updates. Points below the diagonal favor FM.

### *E. Physical Feedback and Flow Supervision*

We examine the common feedback and training choices using the Transformer.

*Local templates for the coupled residual.* At the direct Transformer estimates in the first three development scenes, we project the same coupled residual onto both template sets in (36) using the first 96 RXs and 24 illuminations. The median cosine between the 7,680-entry complex projections is 0.999971, computed before normalization or compression with the real part of the Hermitian inner product. Section V relates this alignment to coupling strength.

TABLE V
JOINT NMSE WITH FEEDBACK AND REPLAY

| | | Straight paths | | Mixed paths |
| --- | --- | --- | --- | --- |
| RXs | Seed | Static | Updated | Updated |
| 384 | 1 | 1.3506 | 0.7087 | 0.4289 |
| 384 | 2 | 1.3226 | 0.7066 | 0.4270 |
| 1,728 | 1 | 1.1424 | 0.3483 | 0.1484 |
| 1,728 | 2 | 1.1381 | 0.3458 | 0.1452 |

*Updated feedback and replay.* From a common checkpoint, we repeat the final 1,200 Transformer updates with identical sample order and field loss per seed. On straight paths we either retain the coarse projection with zero position sensitivities and fitting statistics or recompute all features at each state. With updated features, we also replace one quarter of the interpolated states by replay states.

At full coverage, updating the features to match the current geometry lowers median joint NMSE after eight Transformer steps from about 1.14 to 0.35 (Table V). Replay teaches correction off the interpolation path and lowers it to 0.15. Each change improves every test scene at both RX counts and seeds.

*Velocity and remaining displacement.* The endpoint implied by a velocity at $t_j = j/S$ is $\tilde{x}_1 = x^{[j]} + (1 - t_j)v_\theta$. Eliminating the velocity from (52) gives

$$x^{[j+1]} = x^{[j]} + \frac{\tilde{x}_1 - x^{[j]}}{S - j}. \tag{56}$$

Recomputing the field revises the estimated displacement at each step, while the fraction traversed increases from $1/S$ to one.

A second Transformer predicts $d_\theta$ with target $x_1 - x_t$, evaluates the field at $x_t + d_\theta$, and advances by $\alpha d_\theta$ with fixed $\alpha$. Both models use $t_j = j/8$. In addition to the changing step fraction, velocity supervision weights squared endpoint error by $(1 - t)^{-2}$, emphasizing late corrections.

For each of two seeds we match random initialization, 3,200 cached states, sample order, feedback, and 1,200 updates. Figure 8 compares the resulting update rules on 12 development scenes. With $\alpha = 0.5$, median joint NMSE is 0.801 and 0.868 for the two seeds. FM achieves 0.666 and 0.655, improving all 12 scenes for both seeds. After 20 coupled updates, it retains the advantage in 10 and 11 scenes, respectively.

### *F. Joint Refinement of Positions and Responses*

At 24 illuminations, Table VI compares 20 coupled Adam steps with fresh moments from the original starts, eight-step Transformer estimates, or 120-step Adam fits. We select independently at each stage using all measurements.

TABLE VI
JOINT NMSE BEFORE AND AFTER REFINEMENT

| | Before refinement | | After refinement | |
| --- | --- | --- | --- | --- |
| Initialization | 384 RXs | 1,728 RXs | 384 RXs | 1,728 RXs |
| Original starts | — | — | 0.75080 | 0.60422 |
| Transformer (8) | 0.42862 | 0.14965 | 0.23097 | 0.06998 |
| Per-scene Adam (120) | 0.20987 | 0.06996 | 0.15420 | 0.06482 |

With the same 20 local steps at full coverage, Transformer initialization yields a median joint NMSE of 0.06998 versus 0.60422 from random starts. This approaches the 120-step Adam result of 0.06996. Extending that fit by 20 steps gives 0.06482.

As (28) shows, a coefficient can rescale a modal field but cannot generally correct the relative phase shifts across RXs caused by a displacement. Freezing positions after eight flow steps raises median joint NMSE from 0.06998 to 0.08301 at full coverage and from 0.23097 to 0.27461 at 384 RXs. Joint refinement improves all 32 scenes at both RX counts.

## V. DISCUSSION

### *A. Measurement Design and the Use of Shared Paths*

Equation (26) distinguishes the roles of RX coverage and TX placement. Additional RXs can capture previously missed radiation. A mode unexcited by every measured beam remains invisible regardless of RX density. Redistributing transmissions across sites can diversify the incident field [Fig. 5(a)]. The effective rank in (55) measures this diversity at the scatterers. For a planned link, Proposition 1 further requires that every perturbation affecting the target field to first order also affect at least one measured link.

For a fixed survey, the GNN adjusts how overlapping modal patterns share the residual. The same path weights guide coherent fitting and retrieval of individual observations. By (50), the content scores still control how relative beam preferences vary across RXs. This distinction separates the information supplied by the survey from the use a network makes of it.

## *B. Coherence, Geometry, and Scattering Assumptions*

TABLE VII
JOINT NMSE UNDER CALIBRATION PERTURBATIONS

| Condition | Adam | TF | TF+Adam |
| --- | --- | --- | --- |
| Reference | 0.06739 | 0.11362 | 0.07234 |
| Site phase offsets | 0.09204 | 0.12901 | 0.08630 |
| Coarse error $0.50\lambda$ | 0.75556 | 0.82170 | 0.77902 |
| Modified coefficients | 0.09173 | 0.15420 | 0.09604 |

Table VII varies one condition at a time on 12 development scenes at full coverage. After background subtraction, we introduce independent zero-mean Gaussian phase offsets with standard deviation $10^\circ$, one per measured TX shared across its beams and RXs. The target fields remain unchanged. Amplitude-only data would require phaseless inversion [34].

Position errors change phases on both propagation legs. Increasing the ISAC error from $0.20\lambda$ to $0.50\lambda$ RMS while preserving displacement directions and capping lengths at $1.4\lambda$ has the largest effect, even though all centers remain within the $1.5\lambda$ search radius.

The median relative energy of the higher scattering orders,

$$\frac{\|\boldsymbol{Y}_{\mathrm{tar}} - \boldsymbol{R}_{\mathrm{rx}}(\mathcal{Q})\boldsymbol{T}\boldsymbol{U}_{\mathrm{tar}}\|_{\mathrm{F}}^2}{\|\boldsymbol{Y}_{\mathrm{tar}}\|_{\mathrm{F}}^2},$$

is $3.57 \times 10^{-5}$ at the true parameters on the development targets. This weak coupling is consistent with the close alignment observed in Section IV-E. With stronger coupling, (25) remains exact for nonsingular systems, while the local template may deviate from the coupled sensitivity as $\boldsymbol{A}$ and $\boldsymbol{R}_{\mathrm{rx}}\boldsymbol{K}^{-1}$ depart from $\boldsymbol{U}$ and $\boldsymbol{R}_{\mathrm{rx}}$.

We also regenerate the fields with $t_{im} = (e^{2\mathrm{j}\vartheta} - 1)/2$, satisfying $|1 + 2t_{im}| = 1$ on the isolated-channel passivity boundary [35]. Opposite azimuthal orders at each center, degree, and modal family share a zero-mean Gaussian angle of variance $-\log(1 - 4\sigma_m^2)/2$. The last row of Table VII shows the effect of changing the modal distribution and dependence at fixed $\mathbb{E}|t_{im}|^2 = 2\sigma_m^2$.

# VI. CONCLUSION

A scene can admit several explanations of the measurements and still support accurate prediction on a specified set of links. The decisive property, to first order, is whether a change in illumination or reception makes a previously invisible perturbation observable. In the simulated scenes, distributing the same number of transmissions across more sites improved prediction for both the Transformer and per-scene Adam, even when fitting error increased.

The separation of excitation and reception provides a common basis for survey design and calibration. The Transformer coordinates corrections across scatterers. The GNN additionally shares the two path weights between coherent projection and link attention. It improved on the Transformer in 29 of 32 test scenes when the transmitter, beams, and receivers all changed. At the measured TXs, both networks also recovered field components outside the span of the original beam responses. These predictions used the same scene estimate across all target links.

# APPENDIX
# COMPUTING THE TRANSLATION BETWEEN TWO CENTERS

Each column of $\boldsymbol{C}$ in (8) gives the regular expansion at the target center for one unit outgoing mode at the source. Let $\boldsymbol{d}$ point from the source center to the target center. The same point has local coordinates $\boldsymbol{r}$ and $\boldsymbol{r}' = \boldsymbol{r} - \boldsymbol{d}$, respectively. We index a source column by $(n, m)$ and a target row by $(\ell, p)$. For $\|\boldsymbol{r}'\|_2 < \|\boldsymbol{d}\|_2$, the scalar translation coefficients $a_{n,m}^{\ell,p}(\boldsymbol{d})$ satisfy

$$u_n^m(\boldsymbol{r}) = \sum_{\ell=0}^{\infty} \sum_{p=-\ell}^{\ell} a_{n,m}^{\ell,p}(\boldsymbol{d}) v_\ell^p(\boldsymbol{r}'). \tag{57}$$

To evaluate one coefficient, choose a sphere of radius $0 < r_0 < \|\boldsymbol{d}\|_2$ about the target with $j_\ell(kr_0) \neq 0$. At a unit direction $\widehat{\boldsymbol{u}}$ on this sphere, the source coordinate is $\boldsymbol{d} + r_0\widehat{\boldsymbol{u}}$. Orthogonality of the spherical harmonics gives

$$a_{n,m}^{\ell,p}(\boldsymbol{d}) = \frac{\int_{\mathbb{S}^2} u_n^m(\boldsymbol{d} + r_0\widehat{\boldsymbol{u}}) Y_\ell^{p*}(\widehat{\boldsymbol{u}})\, \mathrm{d}\Omega}{j_\ell(kr_0)},$$

where $\mathrm{d}\Omega$ denotes solid angle.

To obtain the two blocks in (9), evaluate the outgoing waves at $\boldsymbol{r}$ and the regular waves at $\boldsymbol{r}'$. With sums over $\ell \geq 1$ and $-\ell \leq p \leq \ell$, the vector addition theorem reads

$$\begin{aligned} \boldsymbol{M}_{nm}^{\mathrm{out}} &= \sum_{\ell,p} \left( A_{n,m}^{\ell,p} \boldsymbol{M}_{\ell p}^{\mathrm{reg}} + B_{n,m}^{\ell,p} \boldsymbol{N}_{\ell p}^{\mathrm{reg}} \right), \\ \boldsymbol{N}_{nm}^{\mathrm{out}} &= \sum_{\ell,p} \left( B_{n,m}^{\ell,p} \boldsymbol{M}_{\ell p}^{\mathrm{reg}} + A_{n,m}^{\ell,p} \boldsymbol{N}_{\ell p}^{\mathrm{reg}} \right). \end{aligned} \tag{58}$$

The coefficients depend only on the fixed displacement. The curl acts on the basis functions, and $k^{-1}\nabla \times \boldsymbol{M} = \boldsymbol{N}$ by (6). Since $\nabla \cdot \boldsymbol{M} = 0$ and $\nabla^2 \boldsymbol{M} = -k^2 \boldsymbol{M}$ away from the source, $k^{-1}\nabla \times \boldsymbol{N} = \boldsymbol{M}$. Applying this operation to the first line gives the second and explains the repeated blocks in (9).

For any degree $n$ and order $m$, define

$$c_{nm}^{\pm} = \sqrt{(n \mp m)(n \pm m + 1)}, \qquad d_{\pm} = d_x \pm \mathrm{j}d_y,$$

where $(d_x, d_y, d_z)$ are the components of $\boldsymbol{d}$. For fixed $n, \ell$, write $a_{m,p} = a_{n,m}^{\ell,p}(\boldsymbol{d})$. The scalar-to-vector relations of Dufva *et al.* [30, eqs. (67) and (75)] give

$$\begin{aligned} \ell(\ell + 1)A_{n,m}^{\ell,p} &= mp\, a_{m,p} \\ &\quad + 1/2\, c_{nm}^{+} c_{\ell p}^{+} a_{m+1,p+1} \\ &\quad + 1/2\, c_{nm}^{-} c_{\ell p}^{-} a_{m-1,p-1}, \end{aligned} \tag{59}$$

$$\begin{aligned} \frac{\ell(\ell + 1)}{\mathrm{j}k} B_{n,m}^{\ell,p} &= d_z p\, a_{m,p} \\ &\quad + 1/2\, d_{+} c_{\ell p}^{+} a_{m,p+1} \\ &\quad + 1/2\, d_{-} c_{\ell p}^{-} a_{m,p-1}. \end{aligned} \tag{60}$$

Terms with invalid orders vanish. The $\ell = 0$ term has a radial gradient and generates no vector wave in (6). The truncated blocks retain $1 \leq n, \ell \leq L$ and use $[\boldsymbol{C}_A]_{(\ell,p),(n,m)} = A_{n,m}^{\ell,p}$ and $[\boldsymbol{C}_B]_{(\ell,p),(n,m)} = B_{n,m}^{\ell,p}$. For an image path, we use the displacement from the image to the target and apply $\boldsymbol{\Gamma}$ to the source coefficients before translation.